\documentclass[10pt,letterpaper]{amap}
\usepackage{technical-report}
\hypersetup{pdftitle={GameLoop: Recurrent Decision Model for Real-Time Visual Game Control},pdfauthor={Jiacheng Sui, Zhongxu Sun, Zhicheng Liu, Wenlin Liu, Ting-Bing Xu, Huilin Deng, Kangning Niu, Junjun Hu, Zhongliang Zhang, Hongyu Pan, Fan Jiang, Mu Xu},pdfsubject={GameLoop: Recurrent Decision Model for Real-Time Visual Game Control}}
\renewcommand{\authorfont}{\fontsize{10.5}{14}\selectfont}

\title{GameLoop: Recurrent Decision Model\\for Real-Time Visual Game Control}
\author[*]{Jiacheng~Sui}
\author[*]{Zhongxu~Sun}
\author[\dagger]{Zhicheng~Liu}
\author{Wenlin~Liu}
\author{Ting-Bing~Xu}
\author{Huilin~Deng}
\author{Kangning~Niu}
\author{Junjun~Hu}
\author{Zhongliang~Zhang}
\author{Hongyu~Pan}
\author{Fan~Jiang}
\author{Mu~Xu}
\affiliation{\\[3pt]{\affiliationfont\sffamily Amap, Alibaba Group}}

\abstract{%
Real-time visual control requires balancing deliberate reasoning against strict reaction budgets. Existing vision--language--action (VLA) policies face a sharp trade-off: autoregressive controllers suffer serial decoding bottlenecks, whereas fixed-depth parallel policies spend uniform compute regardless of ambiguity. We present \method, a 1B recurrent VLA controller pairing a weight-shared Loop Transformer with a schema-portable, non-autoregressive grouped pointer readout to predict multi-step action chunks in parallel at each loop. High-confidence Loop-1 actions lock individually and guide Loop-2 refinement on remaining uncertain actions via typed cross-loop feedback attention under a decoupled two-update objective. Across all 20 GameDojo games (120 bosses), \method\ eliminates format errors and runs in 141.9~ms per step on a single GPU, achieving 41.7\% Easy Real-Time win rate and 62.8\% boss progress---substantially outperforming 4B GameDojo-4B across all real-time difficulty tiers and fixed-depth inference. Extending \method\ to \bench\ in GTA~V provides a preliminary validation of open-world instruction following (31.0\% vs.\ 16.0\% task completion rate against Qwen3.8-Max).
}

\begin{document}
\raggedbottom
\maketitle
\begingroup
\let\thefootnote\relax
\footnotetext{$^*$Equal contribution. \quad $^\dagger$Project leader.}%
\endgroup
\vspace{-12pt}

\begin{figure}[H]
\centering
\includegraphics[width=.89\linewidth]{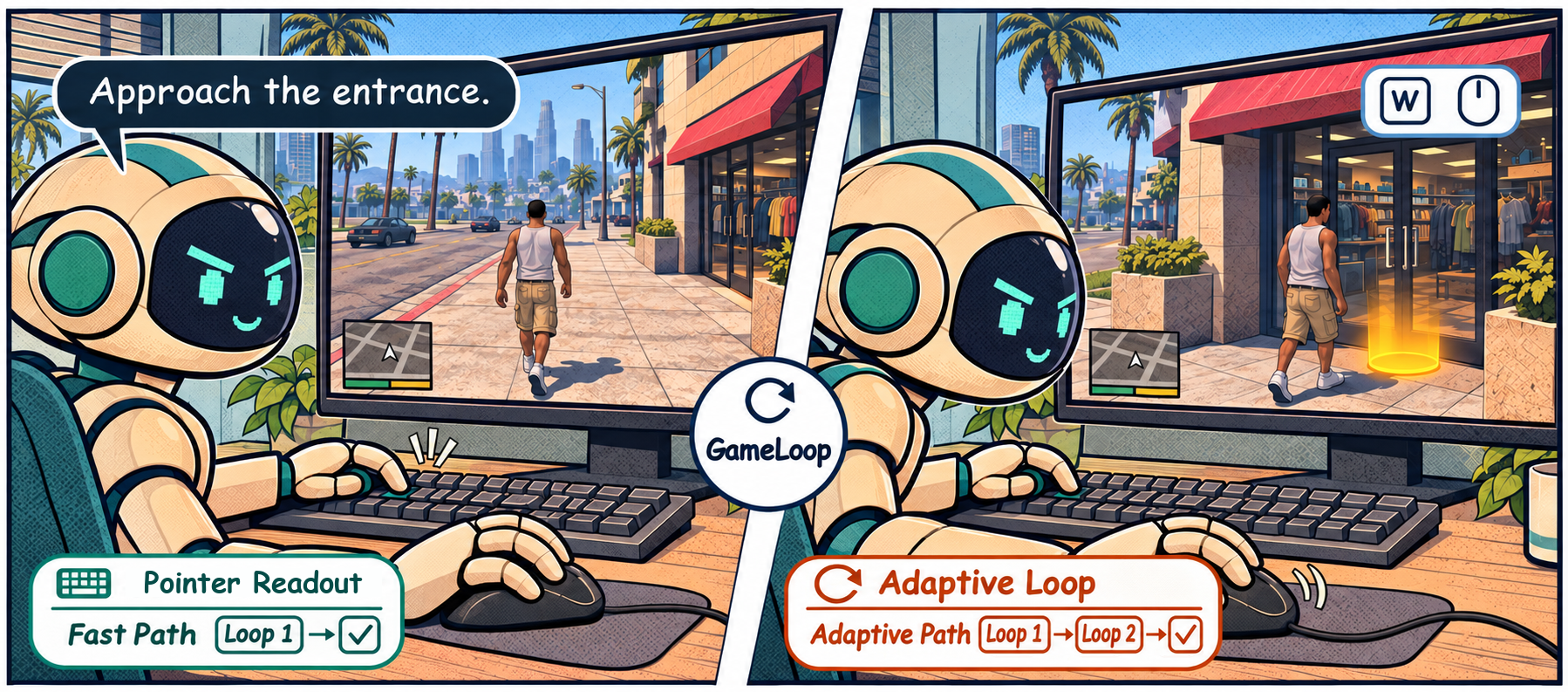}
\caption{\textbf{Adaptive recurrent visual control with \method.} At each observation, \method\ predicts a multi-step action chunk in parallel through a weight-shared Loop Transformer and a grouped pointer readout. When all actions reach high confidence in Loop~1, execution exits immediately; otherwise, confident Loop-1 predictions lock and condition Loop~2 via cross-loop feedback attention to refine only the remaining uncertain actions.}
\label{fig:teaser}
\end{figure}

\clearpage
\section{Introduction}

Interactive agents in video games and embodied environments must select actions continuously as the environment evolves. Allocating additional computation to ambiguous visual states can improve action accuracy, yet every additional forward pass or decoding step directly erodes the available reaction budget. Existing vision--language--action (VLA) architectures \citep{rt2,openvla,pi0} confront this trade-off from opposite extremes: autoregressive controllers generate explicit intermediate reasoning traces \citep{ecot}, but serial token decoding inflates per-step latency and degrades real-time responsiveness---in LOLPlay, for example, increasing explicit reasoning tokens failed to improve task success while starving reaction cadence \citep{lolplay}. Conversely, non-autoregressive parallel action heads eliminate serial decoding overhead \citep{actchunk,diffusionpolicy,openvlaoft}, yet a fixed-depth backbone allocates identical compute to routine traversal and decisive encounters alike. Reconciling accuracy with responsiveness requires a controller whose compute depth adapts per observation while retaining parallel decoding, and whose partial early committed actions condition subsequent refinement on remaining uncertain actions.

To enable adaptive depth without forfeiting parallel execution, we introduce \method\ (Figure~\ref{fig:teaser}), a 1B recurrent controller integrating a weight-shared \emph{Loop Transformer} \citep{universal,saunshi,loopvl} with a schema-portable, non-autoregressive \emph{grouped pointer readout} (inspired by JEV-like pointer-based candidate selection \citep{pointernets,jev}). From each observation history, \method\ predicts a multi-step chunk of consecutive future actions in parallel. At every loop iteration, the shared Loop Transformer refines a joint visual--task--action representation, from which the grouped pointer readout scores candidate discrete keys and continuous mouse choices across the action chunk simultaneously. Because a complete, executable action chunk is produced after Loop~1, inference can exit immediately on high-confidence frames and reserve Loop~2 for ambiguous observations. Decoupling the recurrent compute core from candidate-indexed pointer scoring further provides architectural portability across action spaces: reconfiguring only the compact candidate vocabulary transfers the same architecture from diverse 2D and 3D boss encounters in GameDojo to realistic 3D open-world navigation and camera--keyboard control in GTA~V.

Even within a single action chunk, certainty varies substantially across actions: during combat, maintaining a movement or defensive key may be clear even when strike timing remains ambiguous, while in 3D navigation, committing to forward motion constrains plausible camera rotation. To exploit this asymmetry, we design a selective action-locking and cross-loop feedback mechanism. Locked Loop-1 predictions are preserved in the final action chunk and serve as conditioning context for Loop-2 refinement of the remaining uncertain actions. Overall, \method\ pairs ordinal-aware confidence criteria across discrete and continuous controls with a decoupled two-update training scheme that stabilizes early committed actions before supervising second-loop refinement.

We organize our empirical evaluation from multi-game boss encounters to realistic 3D open-world control. First, we evaluate \method\ across all 20 games and 120 boss encounters of the GameDojo benchmark \citep{gamedojo}, comparing against published baselines (including the 4B autoregressive GameDojo-4B) across Easy, Normal, and Hard difficulties, analyzing scaling with visual-token budgets ($512 \to 1,024 \to 2,048$ tokens per frame) and training data hours, ablating adaptive two-loop execution and training-time lock dynamics, and evaluating cross-boss/zero-shot cross-game generalization as well as real-time deployment on a consumer RTX~4090 GPU. Second, to examine transfer toward realistic 3D open-world control with free-form natural-language instructions and continuous camera motion, we introduce \bench\ in GTA~V and train on a compact $\sim$80-hour corpus of curated gameplay episodes.

Our contributions are threefold:
\begin{enumerate}[leftmargin=1.55em]
  \item \textbf{Adaptive recurrent control with schema-portable parallel readout.} We couple a weight-shared Loop Transformer with a grouped pointer readout over multi-step action chunks, providing single-loop executability, format-safe structured decoding, and architectural portability across multi-game boss encounters and realistic 3D open-world environments.
  \item \textbf{Typed cross-loop feedback and sequential two-update training.} We introduce per-action confidence locking (including an ordinal adjacent-mass rule for continuous mouse axes), typed feedback cross-attention, and a decoupled two-update objective with an adaptive training threshold schedule. This regime prevents cross-loop feedback starvation, improves Easy Real-Time win rate by approximately 12 percentage points over an unconditioned recurrent baseline, and enables adaptive two-loop execution (41.7\% Easy Real-Time win rate at 141.9~ms) to outperform both fixed single-loop (40.3\%) and forced two-loop (36.4\%) inference.
  \item \textbf{Comprehensive multi-game validation and open-world extension.} Across all 20 GameDojo games (120 bosses), single-GPU inference runs in 141.9~ms per step and outperforms the 4B GameDojo-4B baseline in Real-Time boss progress across Easy (62.8\% vs.\ 26.3\%), Normal (31.9\% vs.\ 8.2\%), and Hard (9.5\% vs.\ 2.5\%) tiers, while generalizing zero-shot to unseen bosses and games and remaining competitive on a consumer RTX~4090 GPU. Extending \method\ to \bench\ in GTA~V further provides a preliminary validation of \method's instruction-following capability under a compact training budget (31.0\% vs.\ 16.0\% task completion rate against Qwen3.8-Max).
\end{enumerate}

\section{Related Work}

\textbf{Visual game control and benchmarks.} Learning generalizable policies directly from visual gameplay observations requires reconciling broad multi-game adaptability with continuous real-time interaction \citep{gato,minedojo,dreamerv3}. VPT and follow-up open-world agents learn policies from gameplay videos and multimodal instructions \citep{vpt,steve1,jarvis1}, Cradle and native GUI agents operate general computer interfaces \citep{cradle,osworld,uitars}, and SIMA scales instruction-following agents across 3D virtual worlds \citep{sima}. Recent open-world systems couple multi-scale deliberation with large-scale gameplay pretraining: Lumine distills 2,400 hours of gameplay episodes for real-time action generation \citep{lumine}, MOSS-ZETA pairs a deliberative Brain with a 200~ms policy trained on $\sim$4,000 hours of GTA~V play \citep{mosszeta}, Gamer leverages tens of thousands of hours with sparse reasoning and reinforcement learning (RL) \citep{gamer}, and TaskFrame and The Latent Bridge link slow planning to fast execution \citep{taskframe,latentbridge}. On the evaluation side, GameDojo standardizes 120 boss encounters across 20 2D and 3D games alongside a 4B generalist baseline (GameDojo-4B) using unified 200~ms action packets \citep{gamedojo}. We benchmark comprehensively on GameDojo's full 20-game suite and extend the same architecture to realistic 3D open-world instruction following in GTA~V.

\textbf{Fast action prediction and non-autoregressive readouts.} A central tension in vision--language--action policies is balancing reasoning capacity against real-time actuation latency. Explicit chain-of-thought policies \citep{ecot} and serial autoregressive decoders \citep{rt2,openvla} incur growing token latency that degrades live control \citep{lolplay}. To accelerate decoding, FAST compresses action token sequences \citep{fast}, DeepThinkVLA combines language reasoning with parallel action chunks \citep{deepthink}, OpenVLA-OFT and chunked visuomotor policies adopt parallel non-autoregressive action prediction \citep{actchunk,diffusionpolicy,pi0,openvlaoft}, and real-time chunking methods overlap chunk prediction with execution \citep{rtc,trainingrtc}. However, standard parallel heads bind outputs to fixed environment-specific indices. In parallel, JEV (JEV-27B-VL) \citep{jev} demonstrates that a single-pass System~1 decision head can score typed options directly from contextual hidden states instead of generating autoregressive text tokens, reserving serial decoding for a separate System~2 path. Inspired by JEV-like pointer-based candidate scoring \citep{pointernets,jev}, \method\ generalizes candidate-indexed pointer readout to parallel multi-step action chunks over compact per-game key-combination vocabularies and soft-binned continuous mouse displacements, coupling calibrated per-action uncertainty with a unified weight-shared recurrent loop rather than separate System~1/2 heads.

\textbf{Recurrent depth and adaptive test-time compute.} Weight-shared recurrent architectures increase effective reasoning depth and allocate adaptive test-time compute without expanding parameter count \citep{albert,calm,mod}. Adaptive Computation Time, Universal Transformers, and PonderNet introduce adaptive halting over shared recurrent transformations \citep{act,universal,pondernet}; recent looped and hierarchical recurrent transformers scale latent test-time reasoning \citep{geiping,saunshi,hrm}, and LoopVL extends weight-shared recurrence to visual--language representations \citep{loopvl}. In embodied control, AVA-VLA learns early exit from latent reasoning \citep{avavla}, RD-VLA iterates a weight-tied action head until continuous chunks converge \citep{rdvla}, and iterative parallel decoding methods such as MaskGIT and Discrete Diffusion VLA resolve high-confidence tokens first while permitting subsequent re-masking \citep{maskgit,ddvla}. In \method, commitment operates independently per action and is irreversible within a chunk: locked Loop-1 predictions condition Loop~2 on remaining uncertain actions via typed cross-attention, keeping the full observation state active for Loop~2 and exiting early whenever an entire chunk resolves after Loop~1.

\Needspace{7\baselineskip}
\section{GameLoop}
\label{sec:method}

\textbf{Problem formulation.} At decision step $t$, an interactive visual controller receives an observation history $o_t$---consisting of recent RGB frames, recent actions, and a task prompt---and predicts an action chunk $\mathbf{a}_t = (a_{t,1}, \dots, a_{t,T})$ consisting of $T$ consecutive action steps. Each action step $a_{t,\tau}$ ($\tau \in \{1,\dots,T\}$) comprises $R$ control signals: a discrete keyboard combination together with mouse movements along the horizontal ($X$), vertical ($Y$), and scroll ($Z$) axes. In each prediction, \method\ performs parallel readout over all active control signals across the action chunk (per step for discrete keyboard holds and at the chunk level for aggregated mouse motion), yielding $N_a$ control-signal predictions indexed by $n \in \{1,\dots,N_a\}$, where each control signal $n$ selects from its candidate set $\mathcal{C}_n$.

\begin{figure}[!t]
\centering
\includegraphics[width=\linewidth]{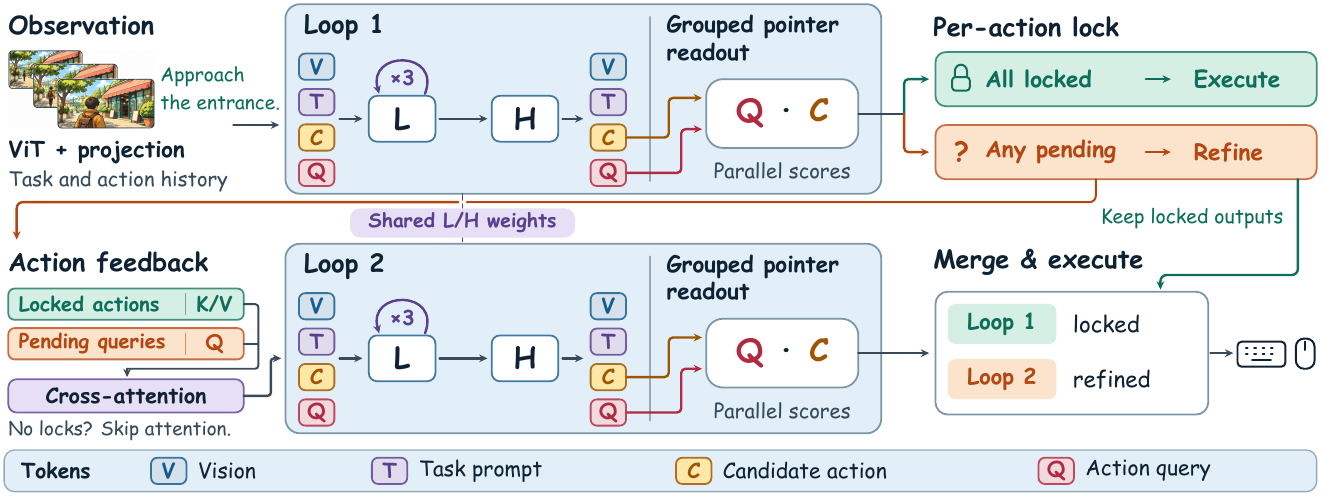}
\vspace{2pt}
{\footnotesize\sffamily\textbf{(a)} Adaptive two-loop recurrent inference and cross-loop feedback routing.}
\par\vspace{7pt}
\includegraphics[width=\linewidth]{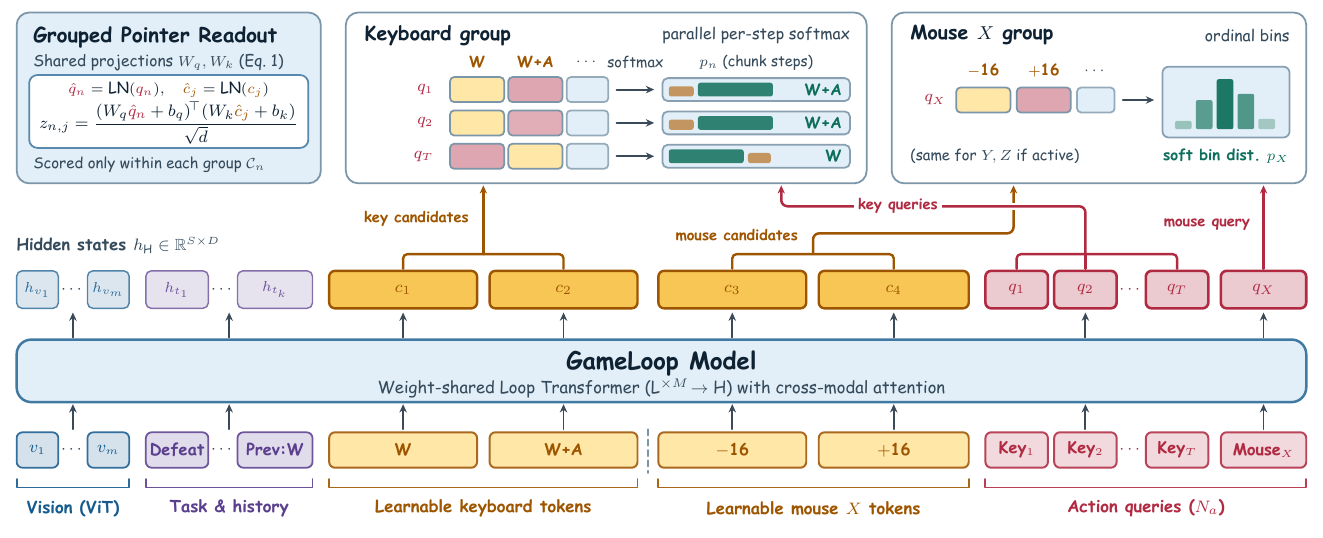}
\vspace{2pt}
{\footnotesize\sffamily\textbf{(b)} Packed input token sequence, high-level hidden states $h_{\mathrm{H}}$, and grouped pointer readout.}
\caption{\textbf{Architecture and grouped pointer readout of \method.} \textbf{(a)} In each loop, the low-level stack ($\mathrm{L}$) runs $M$ inner updates ($M=3$ shown) and the high-level stack ($\mathrm{H}$) runs once. If all actions lock after Loop~1, the chunk executes immediately; otherwise, Loop~2 reuses the shared weights and recurrent state, with locked Loop-1 predictions conditioning unlocked (pending) queries via cross-loop feedback attention. \textbf{(b)} Vision patches, task/history text, one learnable token per candidate, and learnable action queries are packed into one sequence. The hidden states at candidate and query positions, $c_j$ and $q_n$, are projected into a shared matching space to score each control signal's candidate group in parallel (Equation~\ref{eq:pointer}).}
\label{fig:architecture}
\end{figure}

To achieve adaptive reasoning depth while accelerating action prediction, \method\ couples a weight-shared \emph{Loop Transformer} with a non-autoregressive \emph{grouped pointer readout} (Figure~\ref{fig:architecture}). Each loop iteration updates a shared latent visual--language--action representation and scores all $N_a$ control signals in parallel, enabling immediate single-loop execution on unambiguous scenes and feedback-guided Loop-2 refinement on uncertain signals. Below, Section~\ref{sec:backbone} introduces the recurrent backbone; Section~\ref{sec:instantiations} describes the grouped pointer readout; Section~\ref{sec:feedback} details confidence locking and typed cross-loop feedback; and Section~\ref{sec:roundtraining} presents sequential two-update training (concrete architectural dimensions and hyperparameters are summarized in Section~\ref{sec:gamedojo-setup} and Appendix~\ref{app:instantiations}).

\subsection{Shared-Weight Recurrent Visual-Language Backbone}
\label{sec:backbone}

\method\ builds upon the LoopVL architecture \citep{loopvl}, which pairs a frozen Vision Transformer (ViT) encoder \citep{vit} with a weight-shared recurrent language--action backbone of hidden width $D$. At step $t$, the ViT encodes the frames in $o_t$ and projects them into $\mathbb{R}^{D}$, where visual tokens, task and action-history text, learnable candidate tokens, and $N_a$ learnable action queries (one per control signal) are concatenated into the input sequence $X_t \in \mathbb{R}^{S \times D}$ of length $S$.

The recurrent backbone consists of two weight-shared Transformer stacks: a \emph{low-level stack} ($\mathrm{L}$, $N_{\mathrm{L}}$ layers) with hidden state $h_{\mathrm{L}} \in \mathbb{R}^{S \times D}$ (initialized from a learned vector) and a \emph{high-level stack} ($\mathrm{H}$, $N_{\mathrm{H}}$ layers) with hidden state $h_{\mathrm{H}} \in \mathbb{R}^{S \times D}$ (initialized from $X_t$). In each outer loop $k \in \{1,\dots,K\}$, LoopVL first reinjects the original projected visual tokens into $h_{\mathrm{H}}$ at visual positions through a gated visual anchor to preserve visual grounding across loops. Next, $\mathrm{L}$ runs $M$ inner updates ($h_{\mathrm{L}} \leftarrow \mathrm{L}(h_{\mathrm{L}} + h_{\mathrm{H}})$), followed by one update of $\mathrm{H}$ ($h_{\mathrm{H}} \leftarrow \mathrm{H}(h_{\mathrm{H}} + h_{\mathrm{L}})$). Each outer loop therefore provides $M N_{\mathrm{L}} + N_{\mathrm{H}}$ effective Transformer layers without adding parameters. Within step $t$, $h_{\mathrm{L}}$ and $h_{\mathrm{H}}$ persist across loops, while temporal context across steps enters through $o_t$.

\subsection{Schema-Portable Grouped Pointer Readout}
\label{sec:instantiations}

From the loop's high-level hidden states, the grouped pointer readout predicts all $N_a$ control signals in the chunk simultaneously. Rather than binding predictions to a fixed environment-specific classification head, we represent every control signal as candidate selection over options embedded directly in the input sequence so that query and candidate representations co-evolve inside the Loop Transformer:
\begin{itemize}[leftmargin=1.4em]
  \item \emph{Discrete keyboard combinations and scroll.} Each discrete keyboard candidate represents a simultaneously held key combination (including idle). For each game, we rank combinations observed in training gameplay episodes by frequency and retain the compact subset covering $\ge 99\%$ of training steps, casting each step's multi-key output as a single categorical decision over valid combinations; when a game uses the scroll wheel ($Z$), discrete scroll ticks are scored over an integer candidate set in the same way.
  \item \emph{Soft-binned continuous mouse motion.} Continuous mouse displacements along each game's active horizontal ($X$) and vertical ($Y$) axes are discretized onto a non-uniform ordered grid of representative bin centers $\{\mu_j\}$ fitted from training statistics (finer resolution near zero and broader range for rapid turns). To preserve ordinal continuity, each continuous ground-truth displacement $\Delta$ is mapped to a soft target probability distribution $y_n^{\mathrm{soft}}$ over its two bracketing bins $[\mu_{\mathrm{lo}}, \mu_{\mathrm{hi}}]$ \citep{dreamerv3,stopregressing} via linear interpolation weights $(1-w, w)$ with $w = (\Delta - \mu_{\mathrm{lo}})/(\mu_{\mathrm{hi}} - \mu_{\mathrm{lo}})$ (reducing to a one-hot target on exact bin centers).
\end{itemize}

Each candidate $j \in \mathcal{C}_n$ occupies one sequence position. We initialize its learnable vector by averaging the token embeddings of its text label (e.g., \texttt{W+A}). Its contextual embedding $c_j \in \mathbb{R}^{D}$ is the hidden state at that position in $h_{\mathrm{H}}$. Let $q_n \in \mathbb{R}^{D}$ denote the query state in $h_{\mathrm{H}}$ for control signal $n \in \{1,\dots,N_a\}$. We first apply LayerNorm to $q_n$ and $c_j$. We then compute the pointer logit in a $d$-dimensional matching space as
\begingroup
\setlength{\abovedisplayskip}{3pt}\setlength{\belowdisplayskip}{4pt}
\begin{equation}
  \hat{q}_n = \operatorname{LN}(q_n), \qquad \hat{c}_j = \operatorname{LN}(c_j), \qquad
  z_{n,j} = \frac{(W_q \hat{q}_n + b_q)^\top (W_k \hat{c}_j + b_k)}{\sqrt{d}},
  \label{eq:pointer}
\end{equation}
\endgroup
where $(W_q, b_q)$ and $(W_k, b_k)$ are shared linear projections from $\mathbb{R}^{D}$ to $\mathbb{R}^{d}$. Because Equation~\ref{eq:pointer} depends solely on contextual query and candidate embeddings rather than fixed output indices, the readout is permutation-equivariant within each candidate group, structurally precludes syntactic format errors, and transfers directly across distinct control schemas.

\subsection{Per-Action Confidence Locking and Cross-Loop Feedback}
\label{sec:feedback}

After Loop~1, we evaluate prediction confidence independently for each control signal $n \in \{1,\dots,N_a\}$. Given Loop-1 pointer logits $z^{(1)}_{n,j}$ over $\mathcal{C}_n$, let $p^{(1)}_{n,j} = \operatorname{softmax}_{j\in\mathcal{C}_n}(z^{(1)}_{n,j})$. For discrete signals (held-key combinations and discrete scroll) with top-two probabilities $p_1 \ge p_2$, signal $n$ locks ($m_n = 1$) when it clears a probability floor $\eta$ and a margin factor $\gamma$ over the runner-up:
\begin{equation}
  m_n = \mathbf{1}\!\left[p_1 \ge \eta \;\wedge\; p_1 \ge \gamma\, p_2\right],
  \label{eq:lock}
\end{equation}
where $m_n \in \{0,1\}$ is the binary lock indicator for signal $n$. For continuous ordinal mouse axes ($X, Y$), soft-target supervision naturally distributes probability mass across adjacent bins even when motion intent is clear. Letting $k^\star = \arg\max_{j\in\mathcal{C}_n} p^{(1)}_{n,j}$ denote the modal bin and $\sigma_{\mathrm{bin}} = \sqrt{\sum_{j} p^{(1)}_{n,j}(j - \bar{\jmath})^2}$ (with $\bar{\jmath} = \sum_{j} j\, p^{(1)}_{n,j}$) the bin-index standard deviation of $p^{(1)}_n$, an ordinal mouse axis locks under an \emph{ordinal adjacent-mass criterion} when the mode and its stronger neighbor capture at least $\tau_{\mathrm{adj}}$ probability mass with dispersion bounded by $\sigma_{\max}$:
\begin{equation}
  m_n = \mathbf{1}\!\left[p^{(1)}_{n,k^\star} + \max\!\big(p^{(1)}_{n,k^\star-1}, p^{(1)}_{n,k^\star+1}\big) \ge \tau_{\mathrm{adj}} \;\wedge\; \sigma_{\mathrm{bin}} \le \sigma_{\max}\right],
  \label{eq:lock-ordinal}
\end{equation}
with out-of-range boundary neighbor probabilities set to $0$.

Let $\mathcal{L} = \{n \in \{1,\dots,N_a\} : m_n = 1\}$ denote the set of locked Loop-1 control signals. A learned linear map projects the detached input candidate embeddings $e_j \in \mathbb{R}^{D}$ into $\mathbb{R}^{d_{\mathrm{fb}}}$. For each locked signal, we use the selected key-combination vector or the probability-weighted mean of mouse-bin vectors. Adding action-type and time-step embeddings yields the feedback token $f_n \in \mathbb{R}^{d_{\mathrm{fb}}}$.

Collecting $F_{\mathrm{lock}} = [f_n]_{n\in\mathcal{L}} \in \mathbb{R}^{|\mathcal{L}| \times d_{\mathrm{fb}}}$, we update each Loop-1 query state $q_n \in \mathbb{R}^{D}$ ($n \in \{1,\dots,N_a\}$, extracted from $h_{\mathrm{H}}$) prior to Loop~2 via gated residual cross-attention:
\begin{equation}
  \tilde{q}_n = q_n + (1 - m_n)\, W_{\mathrm{out}}\,\operatorname{CrossAttn}\!\big(W_{\mathrm{in}} q_n,\; F_{\mathrm{lock}}\big),
  \label{eq:feedback-update}
\end{equation}
where $W_{\mathrm{in}} \in \mathbb{R}^{d_{\mathrm{fb}} \times D}$ projects queries into the feedback subspace and $W_{\mathrm{out}} \in \mathbb{R}^{D \times d_{\mathrm{fb}}}$ is zero-initialized to preserve the inherited recurrent transition at the start of training. Locked queries ($m_n = 1$) skip this perturbation because their Loop-2 logits are discarded, yet remain in the packed sequence to preserve a fixed layout and serve as context during Loop-2 attention as the updated high-level state $h_{\mathrm{H}}$ (with $\tilde{q}_n$ replacing $q_n$) and carried-forward low-level state $h_{\mathrm{L}}$ proceed into Loop~2.

Loop~2 reuses the shared $\mathrm{L}/\mathrm{H}$ stacks to produce refined logits, and the final chunk merges Loop-1 predictions on locked signals with Loop-2 predictions on unlocked signals. If $\mathcal{L} = \emptyset$, cross-attention is bypassed; if $|\mathcal{L}| = N_a$ at inference, execution terminates immediately after Loop~1 ($K=1$). Whenever at least one signal remains unlocked, the shared stacks process the full sequence in Loop~2 ($K=2$). With a fraction $f$ of fully locked chunks, the mean recurrent depth is $K_{\mathrm{eff}} = 2 - f$, saving a fraction $f/2$ of recurrent backbone forward passes.

\subsection{Sequential Two-Loop Training}
\label{sec:roundtraining}

To counter heavy class imbalance across idle, movement, and rare combat actions, we apply training-only logit adjustment \citep{logitadj} using empirical training priors $\pi_{n,j}$ over each candidate set $\mathcal{C}_n$. From unadjusted pointer logits $z_{n,j}$ (Equation~\ref{eq:pointer}), we form adjusted probabilities $\tilde{p}_{n,j} = \operatorname{softmax}_{j\in\mathcal{C}_n}\!\big(z_{n,j} + \lambda \log \pi_{n,j}\big)$ with adjustment strength $\lambda > 0$. Discrete signals with ground-truth index $y_n \in \mathcal{C}_n$ use cross-entropy, while continuous mouse axes with two-bin soft targets $y_n^{\mathrm{soft}}$ (Section~\ref{sec:instantiations}) use soft-target cross-entropy:
\begin{equation}
  \ell_n^{\mathrm{disc}} = -\log \tilde{p}_{n, y_n},
  \qquad
  \ell_n^{\mathrm{cont}} = -\sum_{j\in\mathcal{C}_n} y_{n,j}^{\mathrm{soft}} \log \tilde{p}_{n,j},
  \label{eq:loss}
\end{equation}
where $\ell_n^{\mathrm{disc}}$ and $\ell_n^{\mathrm{cont}}$ denote the per-signal discrete and continuous supervision losses, respectively.

\begin{figure}[!htbp]
\centering
\includegraphics[width=\linewidth]{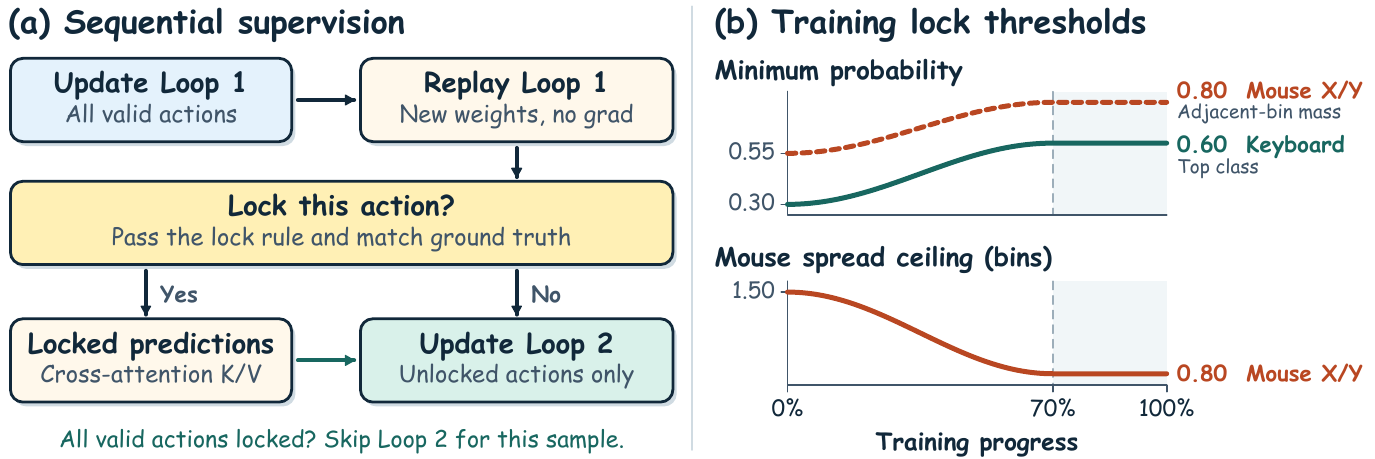}
\caption{\textbf{Sequential two-update training and adaptive lock schedule.} (a) After Step~1 updates Loop~1, a gradient-free Loop-1 replay locks actions that pass both the step-$s$ threshold and ground-truth action agreement; locked predictions then condition Step~2 via cross-loop feedback attention. (b) Discrete actions must clear the confidence floor $\eta(s)$ with a $2\times$ margin over the runner-up; continuous mouse axes must meet the adjacent-two mass floor $\tau_{\mathrm{adj}}(s)$ and dispersion ceiling $\sigma_{\max}(s)$. Shading marks the plateau after fraction $\rho$ of training.}
\label{fig:updates}
\end{figure}

Rather than backpropagating through both loops jointly---which couples unstable early Loop-1 locking decisions with Loop-2 gradients and breaks alignment with inference-time locking---we decouple Loop-1 probability calibration from Loop-2 refinement by splitting each effective batch into two sequential parameter updates (Figure~\ref{fig:updates}a).

\textbf{Adaptive training lock schedule vs.\ fixed inference locking.} Because Loop-1 predictions are under-confident early in training, enforcing strict deployment thresholds from step zero leaves nearly all actions unlocked and starves the cross-loop feedback module of training signal. We therefore anneal each locking threshold $\theta \in \{\eta, \tau_{\mathrm{adj}}, \sigma_{\max}\}$ along a deterministic cosine schedule over the first fraction $\rho \in (0,1]$ of total steps $S_{\mathrm{tot}}$, followed by a flat plateau (Figure~\ref{fig:updates}b):
\begin{equation}
  u(s) = \min\!\left(1,\, \frac{s}{\rho S_{\mathrm{tot}}}\right),
  \qquad
  \alpha(s) = \frac{1}{2}\big(1 - \cos(\pi u(s))\big),
  \qquad
  \theta(s) = \theta_{\mathrm{start}} + \alpha(s)\,(\theta_{\mathrm{end}} - \theta_{\mathrm{start}}),
  \label{eq:lock-schedule}
\end{equation}
where $s \in \{0,\dots,S_{\mathrm{tot}}-1\}$ is the global step, $u(s) \in [0,1]$ is the normalized ramp progress, $\alpha(s) \in [0,1]$ is the cosine interpolation weight, and $\theta_{\mathrm{start}}, \theta_{\mathrm{end}}$ are the initial and target deployment thresholds. At validation and closed-loop inference, we fix all thresholds at $\theta_{\mathrm{end}}$ (Equations~\ref{eq:lock}--\ref{eq:lock-ordinal}).

\textbf{Two-update execution.} Step~1 updates model parameters using the Loop-1 loss (Equation~\ref{eq:loss}) across all valid control signals in the batch. Under the updated weights, Loop~1 is replayed in a gradient-free forward pass. Unlike deployment---which relies solely on predicted confidence---a replayed control signal enters cross-loop feedback (Equation~\ref{eq:feedback-update}) during training only if it passes \emph{both} the step-$s$ adaptive threshold (Equation~\ref{eq:lock-schedule}) \emph{and} ground-truth agreement: exact class match for discrete signals, or expected displacement within tolerance $\delta_{\mathrm{mouse}}$ of the target on continuous mouse axes. Feedback conditions on the policy's own predicted distribution rather than ground-truth labels, while overconfident mistakes that fail agreement remain unlocked so Loop~2 is explicitly trained to correct them. Samples whose valid control signals all lock in Loop~1 skip Loop-2 forward and backward passes during Step~2, aligning training with inference-time early exiting, while Step~2 supervises every remaining unlocked signal.

\Needspace{8\baselineskip}
\section{GameDojo Experiments and Discussion}
\label{sec:gamedojo-eval}

We evaluate \method\ across all 20 games and 120 boss encounters of the GameDojo benchmark \citep{gamedojo}. Specifically, we compare our 1B recurrent pointer controller against published GameDojo baselines and an unconditioned recurrent ablation (Section~\ref{sec:gamedojo-main}), analyze scaling with visual-token budgets and training data hours (Section~\ref{sec:gamedojo-scaling}), ablate adaptive test-time routing and training-time lock dynamics (Section~\ref{sec:gamedojo-ablations}), evaluate cross-boss and zero-shot cross-game generalization (Section~\ref{sec:gamedojo-gen}), benchmark real-time deployment on a consumer-grade RTX~4090 GPU (Section~\ref{sec:gamedojo-4090}), and examine horizon asymmetry and multi-game performance breadth across all 20 titles (Section~\ref{sec:gamedojo-discussion}).

\subsection{Experimental Setup}
\label{sec:gamedojo-setup}

\textbf{Training corpus aligned with GameDojo-4B (240 hours).} GameDojo spans 120 boss-encounter scenarios (6 per game across 20 diverse 2D and 3D titles covering platformers, bullet-hell shooters, fighting games, action RPGs, first-person shooters, racing, and 3D sandbox tasks) over Easy, Normal, and Hard difficulties \citep{gamedojo}. In GameDojo-Data ($\sim$600 hours total), trajectories are generated by encounter-specific behavior-tree expert controllers verified against internal environment states; to train GameDojo-4B (fine-tuned from Qwen3.5-4B), GameDojo curates a balanced 240-hour training subset sampling 40~minutes of verified play per encounter at each difficulty level, formatted as 200~ms Computer-Use Agent (CUA) packets (raw keyboard-and-mouse control rather than high-level game APIs) \citep{gamedojo}. Following this exact 240-hour construction protocol, our corpus comprises 20,009 verified episodes (17,849 training and 2,160 validation episodes; detailed split statistics appear in Appendix~\ref{app:repro}, with per-game key-combination counts and active mouse channels in Table~\ref{tab:gamedojo-vocab}). A 105-hour subset is used solely in Section~\ref{sec:gamedojo-scaling} to isolate data-hour scaling.

\textbf{Implementation and training details.} All \method\ models initialize from the released LoopVL-1B checkpoint, which pairs a 1B recurrent language--action backbone ($D=1536$, $N_{\mathrm{L}}=N_{\mathrm{H}}=16$ layers, $M=3$ inner updates per loop, yielding 64 effective layers per loop and 128 layers for $K=2$) with a frozen Vision Transformer encoder. The grouped pointer readout projects queries and candidates to $d=256$, and the cross-loop feedback module operates at $d_{\mathrm{fb}}=128$ across four 32-dimensional attention heads (adding under 1M trainable parameters). Both the vision encoder and language token embeddings remain frozen during action tuning. Models are trained for one full epoch on the 240-hour corpus using AdamW \citep{adamw}, backbone learning rate $2\times 10^{-5}$, readout/feedback learning rate $10^{-4}$, cosine decay with 5\% warmup, gradient clipping at 1.0, and logit-adjustment strength $\lambda=0.5$. The adaptive lock schedule (Equation~\ref{eq:lock-schedule}) anneals over the first $\rho=0.70$ of training steps from $\eta\!:\!0.30 \to 0.60$ (with margin $\gamma=2$), $\tau_{\mathrm{adj}}\!:\!0.55 \to 0.80$, and $\sigma_{\max}\!:\!1.50 \to 0.80$, using ground-truth agreement tolerance $\delta_{\mathrm{mouse}}=5$ displacement units on continuous mouse axes; validation and inference fix all thresholds at their final plateau values.

\textbf{Evaluation protocol.} All evaluations follow GameDojo's full 20-game, 120-boss protocol under two clock regimes: \emph{Time-Paused} (pausing simulation during model inference, capped at 300 chunks / 60~s) and unpaused \emph{Real-Time} (keeping simulation running continuously without pausing during model inference, capped at 900 chunks / 180~s). We report macro Win Rate (WR\%), Progress / normalized boss damage (PG\%), and mean/P95 per-step inference latency. Unless otherwise specified, every \method\ evaluation spans 360 episodes per condition (120 bosses $\times$ 3 fixed seeds) on a single NVIDIA H100 GPU in standard BF16 precision with FlashAttention-2 \citep{flashattn2}, without serving acceleration frameworks such as vLLM \citep{vllm}. Published GameDojo baselines \citep{gamedojo} are marked with $^\dagger$.

\subsection{Main Results and Cross-Loop Feedback Analysis}
\label{sec:gamedojo-main}

\begin{table}[!t]
\centering
\caption{\textbf{Comparison of \method\ against published GameDojo baselines across all 20 games (120 bosses, CUA mode).} Reports macro Win Rate (WR\%) and Progress / normalized boss damage (PG\%); Hard WR is 0.0\% for all listed models. Parameter counts follow published model conventions (\method\ builds on LoopVL-1B; architectural details in Appendix~\ref{app:instantiations}). Baseline results ($^\dagger$) are reported from \citep{gamedojo} (GameDojo-4B and Qwen3.5-4B latencies measured with local vLLM BF16); ``--'' denotes unreported latencies.}
\label{tab:gamedojo-main}
\small
\setlength{\tabcolsep}{2.4pt}
\begin{tabularx}{\linewidth}{@{}Yccccccc@{}}
\toprule
Model & Params & \shortstack{Easy Paused\\(WR / PG)} & \shortstack{Easy RT\\(WR / PG)} & \shortstack{Normal Paused\\(WR / PG)} & \shortstack{Normal RT\\(WR / PG)} & \shortstack{Hard P/RT\\(PG / PG)} & \shortstack{RT Lat\\(ms)} \\
\midrule
\multicolumn{8}{@{}l}{\emph{Published GameDojo Baselines~\citep{gamedojo}$^\dagger$}} \\
Random$^\dagger$ & -- & 9.7 / 19.0 & 9.4 / 19.2 & 0.0 / 6.8 & 0.0 / 6.8 & 2.3 / 2.3 & -- \\
GPT-6.1-Sol$^\dagger$ & Closed & \textbf{58.3 / 78.1} & 2.5 / 13.7 & 3.3 / \textbf{44.6} & 0.0 / 2.9 & \textbf{13.2} / 0.7 & -- \\
GPT-6-Luna$^\dagger$ & Closed & 25.8 / 58.6 & 0.0 / 7.1 & 0.0 / 28.1 & 0.0 / 1.5 & 8.2 / 0.5 & -- \\
Qwen3.5-4B (zero-shot)$^\dagger$ & 4B & 0.3 / 6.7 & 0.0 / 2.8 & 0.0 / 1.9 & 0.0 / 1.2 & 0.6 / 0.4 & 900 \\
GameScaling-9B-S3$^\dagger$ & 9B & 4.2 / 16.2 & 0.0 / 5.8 & 0.0 / 5.3 & 0.0 / 1.5 & 1.8 / 0.5 & -- \\
Gamer-35B-A3B$^\dagger$ & 35B & 4.2 / 12.9 & 0.8 / 6.6 & 0.0 / 3.3 & 0.0 / 2.0 & 1.0 / 0.5 & -- \\
GameDojo-4B (240-hour)$^\dagger$ & 4B & 52.2 / 76.7 & 6.4 / 26.3 & \textbf{11.9} / 40.3 & 0.0 / 8.2 & 11.8 / 2.5 & 740 \\
\midrule
\multicolumn{8}{@{}l}{\emph{\method\ (Ours, 240-hour Training)}} \\
\textbf{\method} & \textbf{1B} & 38.6 / 61.2 & \textbf{41.7 / 62.8} & 1.7 / 27.9 & \textbf{6.9 / 31.9} & 8.1 / \textbf{9.5} & \textbf{141.9} \\
\bottomrule
\end{tabularx}
\end{table}

\textbf{\method\ vs.\ published GameDojo baselines.} Table~\ref{tab:gamedojo-main} compares our 1B \method\ controller against all published GameDojo CUA baselines across 120 bosses and three difficulty tiers. Under \emph{Real-Time} unpaused execution, serial autoregressive decoding degrades severely across every frontier and domain-tuned baseline: even with local vLLM serving, 4B GameDojo-4B exceeds 700~ms per step and collapses across all three tiers, while closed frontier and generalist models fall to near-zero win rates. By contrast, parallel recurrent decoding keeps \method\ well below the 200~ms tick (over $5\times$ faster than GameDojo-4B), delivering $6.5\times$ its Easy Real-Time win rate and $2.4\times$ its progress, standing as the only learned model to secure Normal Real-Time victories, and nearly quadrupling Hard Real-Time progress. Under \emph{Time-Paused} play, where inference latency is removed, larger models retain an advantage on Easy relative to our 1B single-epoch policy, while the shorter 300-step Paused horizon cap further constrains longer Normal and Hard fights (analyzed in Section~\ref{sec:gamedojo-discussion}).

\textbf{Effect of typed cross-loop feedback (\method\ vs.\ \method-Reference).} To isolate the contribution of per-action confidence locking, typed feedback cross-attention, and sequential two-update training, we compare \method\ against an unconditioned recurrent baseline without locking or cross-loop feedback, denoted \method-Reference, under identical initialization, trainable scope, 240-hour data, and native $854\times 480$ resolution with a 1,024-token visual budget (Table~\ref{tab:gamedojo-ref-vs-fb}). Specifically, \method-Reference trains the identical architecture under a standard deep-supervision objective $(0.3\ell^{(1)} + \ell^{(2)})/1.3$, where $\ell^{(1)}$ and $\ell^{(2)}$ denote the mean Loop-1 and Loop-2 losses across valid control signals (Equation~\ref{eq:loss}) and 0.3 weights auxiliary Loop-1 supervision. Without cross-loop feedback, adding a second recurrent loop increases latency while providing no Real-Time win-rate gain and slightly hurting Paused win rate. Introducing typed cross-loop feedback and sequential two-update training raises win rate by over 11 percentage points and substantially boosts progress across both clock regimes, while simultaneously lowering mean latency below unconditioned two-loop inference through selective Loop-1 early exiting.

\begin{table}[!ht]
\centering
\caption{\textbf{Controlled comparison between \method\ and the unconditioned \method-Reference baseline (120 Easy bosses, 240-hour corpus).} Both models use native $854\times 480$ resolution (1,024 visual tokens) under identical initialization and 1-epoch training. L1 Exit (\%) is the share of fully locked chunks exiting after Loop~1, and FB (\%) is the share of partially locked chunks activating cross-loop feedback in Loop~2 (with the remainder entering Loop~2 all-unlocked).}
\label{tab:gamedojo-ref-vs-fb}
\small
\setlength{\tabcolsep}{2.8pt}
\begin{tabularx}{\linewidth}{@{}Yccccc@{}}
\toprule
Variant / inference mode & \shortstack{Easy Paused\\(WR / PG)} & \shortstack{Easy RT\\(WR / PG)} & \shortstack{RT Lat / P95\\(ms)} & \shortstack{L1 Exit\\(\%)} & \shortstack{FB\\(\%)} \\
\midrule
\method-Reference ($K{=}1$, no feedback) & 16.67 / 42.68 & 23.33 / 46.06 & \textbf{52.4 / 55.3} & 100.0 & 0.0 \\
\method-Reference ($K{=}2$, no feedback) & 14.72 / 45.41 & 23.33 / 47.75 & 86.6 / 92.2 & 0.0 & 0.0 \\
\textbf{\method\ (Adaptive, with feedback)} & \textbf{30.00 / 54.01} & \textbf{35.28 / 57.06} & 74.7 / 88.7 & 36.4 & 46.4 \\
\bottomrule
\end{tabularx}
\end{table}

\subsection{Scaling Analysis: Visual-Token Budgets and Training Data Hours}
\label{sec:gamedojo-scaling}

We next examine scaling along two controlled axes: per-frame visual-token budget on the 240-hour corpus (Table~\ref{tab:scaling-tokens}) and training data hours under matched single-epoch training (Table~\ref{tab:scaling-data}).

\begin{table}[!ht]
\centering
\caption{\textbf{Visual-token budget scaling across all 20 GameDojo games (120 Easy bosses, 240-hour corpus).} Evaluates $320\times 180$ (512 tokens) and native $854\times 480$ (1,024 and 2,048 tokens) under matched 1-epoch training.}
\label{tab:scaling-tokens}
\small
\setlength{\tabcolsep}{2.0pt}
\begin{tabularx}{\linewidth}{@{}Ycccccc@{}}
\toprule
Model (resolution, visual tokens) & \shortstack{Easy Paused\\(WR / PG)} & \shortstack{Paused Lat\\(ms / P95)} & \shortstack{Easy RT\\(WR / PG)} & \shortstack{RT Lat\\(ms / P95)} & \shortstack{L1 Exit\\(RT \%)} & \shortstack{FB\\(RT \%)} \\
\midrule
\method-Reference ($320\times 180$, 512) & 9.72 / 34.52 & 45.7 / 54.4 & 14.17 / 36.37 & 45.0 / 49.6 & 0.0 & 0.0 \\
\method-Reference ($854\times 480$, 1,024) & 14.72 / 45.41 & 84.1 / 87.0 & 23.33 / 47.75 & 86.6 / 92.2 & 0.0 & 0.0 \\
\addlinespace[3pt]
\method\ ($854\times 480$, 1,024) & 30.00 / 54.01 & 75.3 / 91.2 & 35.28 / 57.06 & 74.7 / 88.7 & 36.4 & 46.4 \\
\textbf{\method\ ($854\times 480$, 2,048)} & \textbf{38.61 / 61.21} & 142.6 / 174.6 & \textbf{41.67 / 62.80} & 141.9 / 173.2 & 36.0 & 49.1 \\
\bottomrule
\end{tabularx}
\end{table}

\textbf{Visual-token budget scaling ($512 \to 1,024 \to 2,048$ tokens/frame).} Table~\ref{tab:scaling-tokens} confirms that visual fidelity is a primary driver of closed-loop control quality whenever inference remains within the 200~ms deadline. Expanding the per-frame visual-token budget yields consistent, monotonic gains in both win rate and boss progress across both clock regimes---for \method-Reference when moving from downsampled $320\times 180$ to native $854\times 480$ inputs, and for \method\ when doubling native density from 1,024 to 2,048 tokens---while keeping mean and P95 latency safely inside the 200~ms tick with stable Loop-1 early-exit behavior.

\begin{table}[!ht]
\centering
\caption{\textbf{Training data hours scaling (105 hours vs.\ 240 hours, 120 Easy bosses).} Compares \method-Reference at $320\times 180$ (512 visual tokens) after one full epoch on the 105-hour subset versus the 240-hour corpus.}
\label{tab:scaling-data}
\small
\setlength{\tabcolsep}{2.4pt}
\begin{tabularx}{\linewidth}{@{}Ycccc@{}}
\toprule
Model (training corpus) & \shortstack{Easy Paused\\(WR / PG)} & \shortstack{Paused Lat\\(ms / P95)} & \shortstack{Easy RT\\(WR / PG)} & \shortstack{RT Lat\\(ms / P95)} \\
\midrule
\method-Reference (105 hours) & \textbf{10.00} / 29.52 & 42.5 / 49.4 & 13.33 / 31.36 & 41.8 / 45.4 \\
\textbf{\method-Reference (240 hours)} & 9.72 / \textbf{34.52} & 45.7 / 54.4 & \textbf{14.17 / 36.37} & 45.0 / 49.6 \\
\bottomrule
\end{tabularx}
\end{table}

\textbf{Training data hours scaling (105 hours $\to$ 240 hours).} Table~\ref{tab:scaling-data} isolates data-scale effects under matched single-epoch 512-token \method-Reference training (105-hour subset details in Appendix~\ref{app:repro}). Expanding training data from 105 to 240 hours consistently improves sustained boss progress by roughly 5 percentage points across both clock modes while modestly lifting Real-Time win rate and maintaining Paused parity. Even under a compact visual bottleneck, broader gameplay coverage meaningfully strengthens sustained combat consistency, complementing the visual-budget gains in Table~\ref{tab:scaling-tokens}.

\subsection{Ablations: Adaptive Routing and Training Dynamics}
\label{sec:gamedojo-ablations}

\begin{table}[!hbp]
\centering
\caption{\textbf{Test-time loop-depth ablation of \method\ (2,048 visual tokens, 120 Easy bosses).} Evaluates the same trained \method\ model under three test-time routing modes: Fixed Loop~1 ($K{=}1$), Forced Loop~2 ($K{=}2$, preserving locked Loop-1 outputs on partially locked chunks while forcing Loop~2 to re-evaluate and overwrite all-locked Loop-1 chunks instead of exiting early), and Adaptive Early Exit + Feedback.}
\label{tab:loop-depth-ablation}
\small
\setlength{\tabcolsep}{2.6pt}
\begin{tabularx}{\linewidth}{@{}Ycccccc@{}}
\toprule
Inference routing mode & Clock & \shortstack{Lat / P95\\(ms)} & \shortstack{L1 Exit\\(\%)} & \shortstack{FB\\(\%)} & \shortstack{WR\\(\%)} & \shortstack{PG\\(\%)} \\
\midrule
Fixed Loop~1 ($K{=}1$, no feedback) & Paused & 93.0 / 96.2 & 100.0 & 0.0 & 35.56 & 59.11 \\
Fixed Loop~1 ($K{=}1$, no feedback) & RT & \textbf{92.9 / 96.1} & 100.0 & 0.0 & 40.28 & 60.87 \\
\addlinespace[2pt]
Forced Loop~2 + Feedback ($K{=}2$) & Paused & 171.3 / 175.3 & 0.0 & 54.0 & 30.83 & 56.53 \\
Forced Loop~2 + Feedback ($K{=}2$) & RT & 171.6 / 175.8 & 0.0 & 58.2 & 36.39 & 59.42 \\
\midrule
\textbf{Adaptive Early Exit + Feedback (Ours)} & Paused & 142.6 / 174.6 & 36.4 & 46.1 & \textbf{38.61} & \textbf{61.21} \\
\textbf{Adaptive Early Exit + Feedback (Ours)} & RT & 141.9 / 173.2 & 36.0 & 49.1 & \textbf{41.67} & \textbf{62.80} \\
\bottomrule
\end{tabularx}
\end{table}

\begin{figure}[!htbp]
\centering
\begin{tikzpicture}[x=0.90cm,y=0.095cm]
  \fill[reportpale,opacity=0.65] (0.0,0) rectangle (6.760,47);
  \draw[draw=reportink,line width=0.8pt] (0.0,0) -- (13.8,0);
  \draw[draw=reportink,line width=0.8pt] (0.0,0) -- (0.0,47);
  \foreach \y in {10,20,30,40} {
    \draw[draw=reportline!55,densely dotted] (0.0,\y) -- (13.8,\y);
    \node[left,font=\scriptsize\sffamily,text=reportmuted] at (-0.12,\y) {\y\%};
  }
  \foreach \x/\lbl in {0.937/50, 2.640/75, 3.848/100, 5.551/150, 6.760/200, 8.463/300, 10.608/500, 12.582/800, 13.519/1000} {
    \draw[draw=reportline!55,densely dotted] (\x,0) -- (\x,47);
    \node[below,font=\scriptsize\sffamily,text=reportmuted] at (\x,-1.2) {\lbl};
  }
  \node[below,font=\footnotesize\sffamily,text=reportink] at (6.9,-6.2) {Mean wall-clock step latency (ms, log scale)};
  \node[rotate=90,font=\footnotesize\sffamily,text=reportink] at (-1.15,23.5) {20-Game Easy Real-Time Win Rate (\%)};
  \draw[draw=reportblue,dashed,line width=1.05pt] (6.760,0) -- (6.760,47);
  \node[below right,font=\scriptsize\sffamily\bfseries,text=reportblue,align=left,fill=white,inner sep=1.2pt] at (6.94,45.5) {200~ms control tick\\(per-decision deadline)};
  \node[right,font=\scriptsize\sffamily,text=reportmuted,align=left,fill=reportpale,inner sep=1pt] at (0.22,6.2) {Sub-200~ms real-time regime\\(single-GPU H100)};
  \node[left,font=\scriptsize\sffamily,text=reportmuted,align=right,fill=white,inner sep=1pt] at (13.65,24.0) {Over-deadline regime\\(autoregressive baselines)};
  \draw[draw=reportmuted!70,densely dashed,line width=0.8pt] (0.495,14.17) -- (3.244,23.33);
  \draw[draw=reportmuted!85,densely dotted,line width=0.9pt] (1.134,23.33) -- (3.244,23.33);
  \draw[draw=reportblue!50,densely dashed,line width=0.9pt] (2.623,35.28) -- (5.318,41.67);
  \draw[draw=reportblue,line width=1.25pt] (3.539,40.28) -- (5.318,41.67) -- (6.116,36.39);
  \fill[reportink] (0.495,14.17) circle (2.5pt);
  \node[right,font=\scriptsize\sffamily,text=reportink,fill=reportpale,inner sep=0.8pt] at (0.68,14.2) {512 tok Ref (14.2\%)};
  \fill[reportmuted] (1.134,23.33) circle (2.4pt);
  \fill[reportmuted] (3.244,23.33) circle (2.4pt);
  \node[above,font=\scriptsize\sffamily,text=reportmuted,fill=reportpale,inner sep=0.8pt] at (2.05,24.4) {1,024 tok Ref $K{=}1,2$ (23.3\%)};
  \fill[reportblue!85!black] (2.623,35.28) circle (2.9pt);
  \node[right,font=\scriptsize\sffamily,text=reportink,align=left,fill=reportpale,inner sep=0.8pt] at (2.82,32.5) {1,024 tok GameLoop\\(35.3\%)};
  \fill[reportblue] (3.539,40.28) circle (2.7pt);
  \node[left,font=\scriptsize\sffamily,text=reportink,align=right,fill=reportpale,inner sep=0.8pt] at (3.35,40.2) {2,048 Fixed $K{=}1$\\(40.3\%)};
  \fill[reportblue] (5.318,41.67) circle (3.8pt);
  \draw[draw=white,line width=0.85pt] (5.318,41.67) circle (3.8pt);
  \node[above,font=\scriptsize\sffamily\bfseries,text=reportblue,align=center,fill=reportpale,inner sep=0.9pt] at (3.85,44.0) {2,048 GameLoop (141.9~ms): 41.7\% WR};
  \fill[reportblue] (6.116,36.39) circle (2.7pt);
  \draw[draw=reportblue!70,densely dotted,line width=0.6pt] (6.18,36.39) -- (6.95,36.4);
  \node[right,font=\scriptsize\sffamily,text=reportblue!80!black,fill=white,inner sep=0.8pt] at (6.97,36.4) {2,048 Forced $K{=}2$ (36.4\%)};
  \fill[red!75!black] (12.255,6.40) ++(-2.6pt,-2.6pt) rectangle ++(5.2pt,5.2pt);
  \draw[draw=red!65!black,densely dotted,line width=0.55pt] (12.255,7.3) -- (11.55,12.5);
  \node[above,font=\scriptsize\sffamily,text=red!75!black,align=center,fill=white,inner sep=0.8pt] at (11.20,12.6) {GameDojo-4B$^\dagger$\\(740~ms, 6.4\%)};
  \fill[red!55!black] (13.077,0.50) ++(-2.4pt,-2.4pt) rectangle ++(4.8pt,4.8pt);
  \draw[draw=reportmuted!80,densely dotted,line width=0.55pt] (13.077,1.4) -- (12.40,4.2);
  \node[left,font=\scriptsize\sffamily,text=reportmuted,align=right,fill=white,inner sep=0.8pt] at (11.80,3.8) {Qwen3.5-4B$^\dagger$ (900~ms, 0.0\%)};
\end{tikzpicture}
\caption{\textbf{Inference latency versus 120-boss Easy Real-Time win rate.} Every \method\ configuration executes well below the 200~ms control tick: scaling visual tokens steadily raises win rate for both \method-Reference and \method, and adaptive early exiting forms an inverted-U peak over Fixed $K{=}1$ and Forced $K{=}2$. By contrast, 4B autoregressive baselines ($^\dagger$ \citep{gamedojo}) exceed 700~ms and collapse under unpaused Real-Time play.}
\label{fig:latency-pareto}
\end{figure}
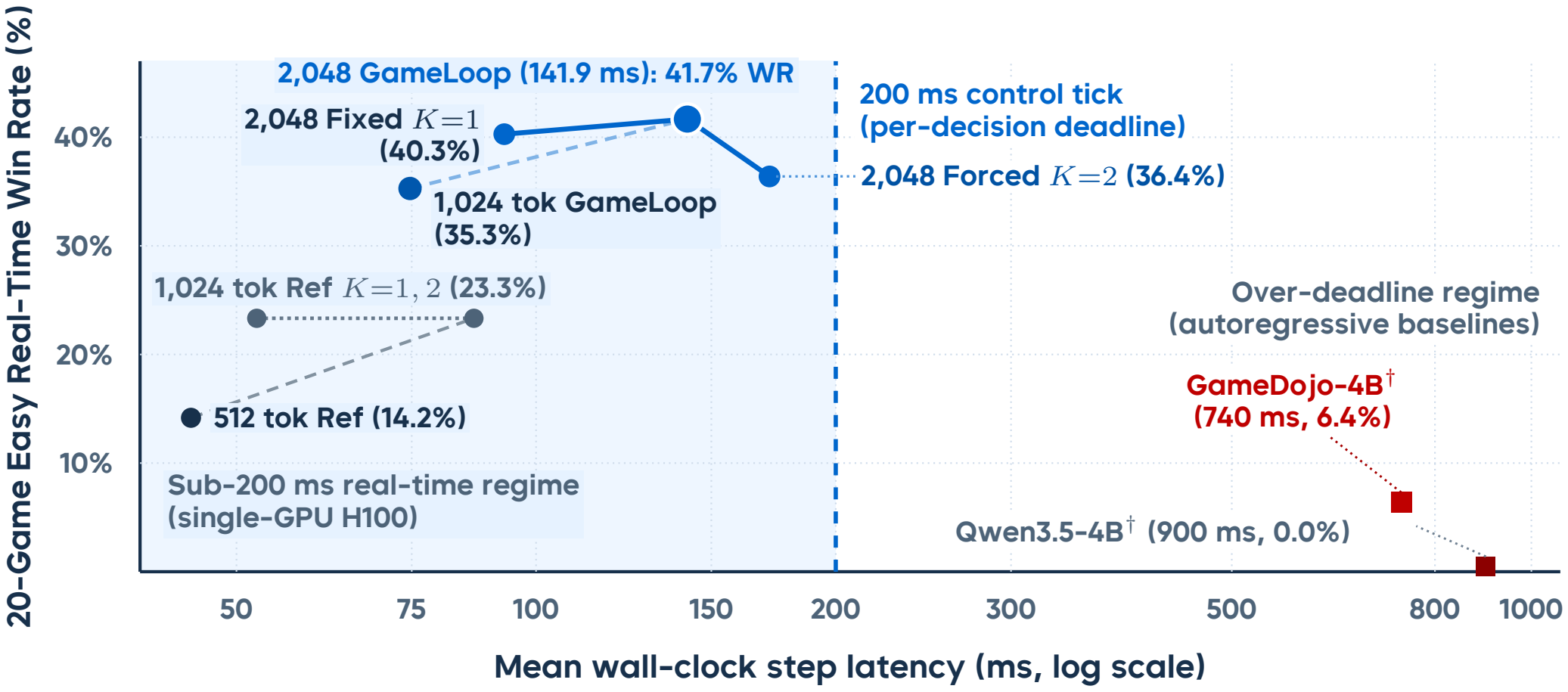

\textbf{Adaptive early exiting outperforms fixed-depth routing.} Table~\ref{tab:loop-depth-ablation} and Figure~\ref{fig:latency-pareto} ablate test-time loop routing on our 2,048-token \method\ model. Rather than trading accuracy monotonically for depth, selective early exiting forms a clear inverted-U peak, surpassing both Fixed $K{=}1$ and Forced $K{=}2$ across both clock regimes while saving nearly 30~ms per step relative to Forced $K{=}2$. This behavior follows directly from sequential two-update training (Section~\ref{sec:roundtraining}): samples whose valid control signals all lock in Loop~1 skip Step-2 supervision, so disabling early exit under Forced $K{=}2$---which preserves locked Loop-1 predictions on partially locked chunks but forces Loop~2 to overwrite actions on Loop-1 all-locked chunks---pushes Loop~2 onto off-distribution fully locked scenes and degrades confident Loop-1 predictions. Combined with Table~\ref{tab:gamedojo-ref-vs-fb}---where unconditioned Loop~2 adds no Real-Time win-rate gain---these findings confirm that cross-loop feedback and selective early exiting are jointly necessary for productive multi-loop refinement.

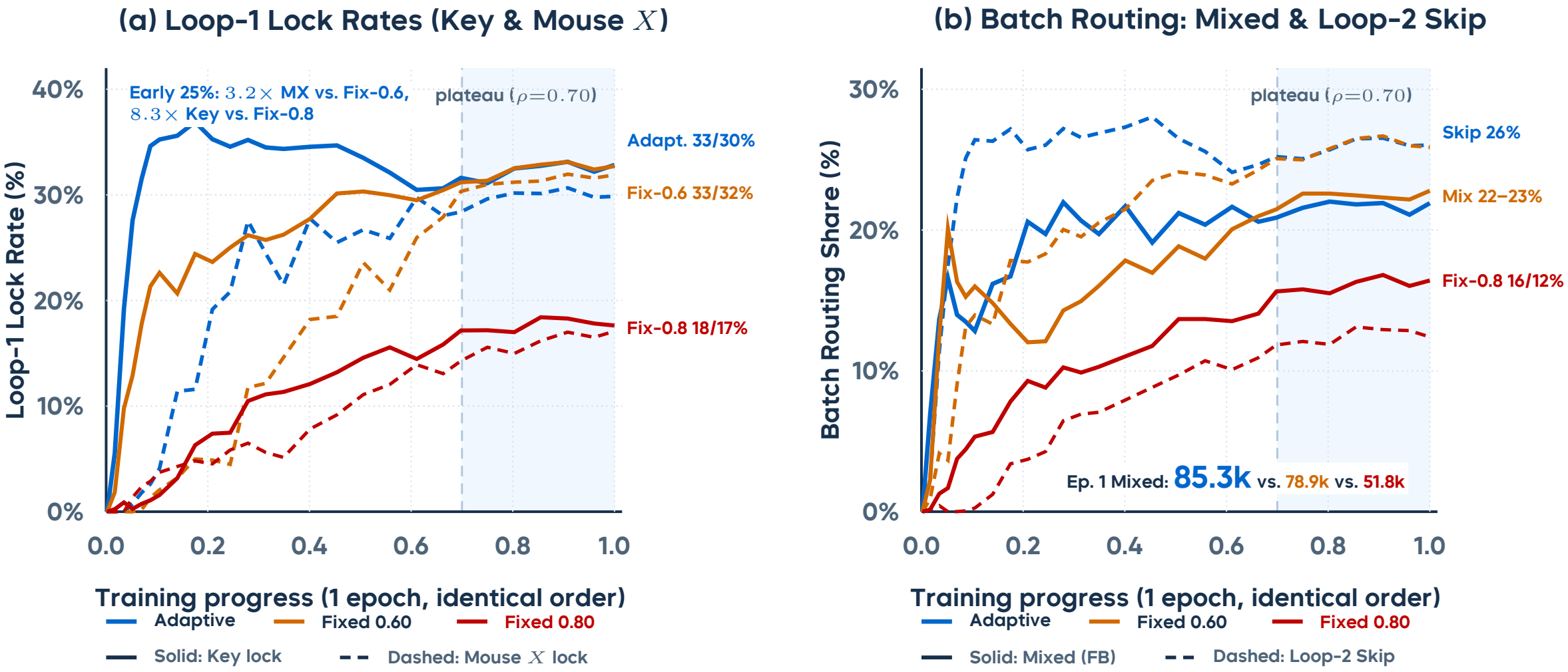
\begin{figure}[!t]
\centering
\begin{tikzpicture}[font=\scriptsize\sffamily]
  \begin{scope}[x=5.05cm,y=0.105cm]
    \fill[reportpale,opacity=0.60] (0.70,0) rectangle (1.00,42);
    \draw[draw=reportline!90,densely dashed,line width=0.55pt] (0.70,0) -- (0.70,42);
    \node[anchor=north east,font=\tiny\sffamily,text=reportmuted] at (0.99,41.3) {plateau ($\rho{=}0.70$)};
    \node[anchor=south west,font=\footnotesize\sffamily\bfseries,text=reportink] at (0.0,43.8) {(a) Loop-1 Lock Rates (Key \& Mouse~$X$)};
    \draw[draw=reportink,line width=0.75pt] (0,0) -- (1.015,0);
    \draw[draw=reportink,line width=0.75pt] (0,0) -- (0,42);
    \foreach \y in {0,10,20,30,40} {
      \ifnum\y>0 \draw[draw=reportline!50,densely dotted] (0,\y) -- (1.015,\y); \fi
      \node[left,text=reportmuted] at (-0.018,\y) {\y\%};
    }
    \foreach \x/\lbl in {0.0/0.0, 0.2/0.2, 0.4/0.4, 0.6/0.6, 0.8/0.8, 1.0/1.0} {
      \ifdim\x pt>0pt \draw[draw=reportline!45,densely dotted] (\x,0) -- (\x,42); \fi
      \node[below,text=reportmuted] at (\x,-1.2) {\lbl};
    }
    \node[below,font=\scriptsize\sffamily,text=reportink] at (0.50,-6.0) {Training progress (1~epoch, identical order)};
    \node[rotate=90,font=\scriptsize\sffamily,text=reportink] at (-0.175,21) {Loop-1 Lock Rate (\%)};
    \draw[draw=reportblue,line width=1.25pt]
      (0.002,0.00) -- (0.017,5.55) -- (0.035,19.20) -- (0.052,27.59) -- (0.070,31.55) -- (0.087,34.62) -- (0.105,35.24) -- (0.140,35.60) -- (0.175,36.90) -- (0.209,35.27) -- (0.244,34.56) -- (0.279,35.20) -- (0.314,34.49) -- (0.349,34.35) -- (0.401,34.55) -- (0.454,34.68) -- (0.506,33.50) -- (0.558,32.11) -- (0.611,30.47) -- (0.663,30.62) -- (0.698,31.61) -- (0.750,31.11) -- (0.803,32.50) -- (0.855,32.75) -- (0.908,33.13) -- (0.960,32.19) -- (1.000,32.83);
    \draw[draw=reportblue,densely dashed,line width=1.05pt]
      (0.002,0.00) -- (0.017,0.00) -- (0.035,0.00) -- (0.052,0.75) -- (0.070,1.81) -- (0.087,2.62) -- (0.105,4.09) -- (0.140,11.40) -- (0.175,11.59) -- (0.209,19.16) -- (0.244,20.82) -- (0.279,27.53) -- (0.314,24.45) -- (0.349,21.50) -- (0.401,27.75) -- (0.454,25.49) -- (0.506,26.70) -- (0.558,25.88) -- (0.611,29.74) -- (0.663,28.03) -- (0.698,28.39) -- (0.750,29.62) -- (0.803,30.17) -- (0.855,30.13) -- (0.908,30.66) -- (0.960,29.77) -- (1.000,29.86);
    \draw[draw=orange!82!black,line width=1.15pt]
      (0.002,0.00) -- (0.017,1.85) -- (0.035,9.79) -- (0.052,12.90) -- (0.070,17.81) -- (0.087,21.34) -- (0.105,22.62) -- (0.140,20.67) -- (0.175,24.41) -- (0.209,23.64) -- (0.244,25.01) -- (0.279,26.18) -- (0.314,25.73) -- (0.349,26.23) -- (0.401,27.73) -- (0.454,30.13) -- (0.506,30.32) -- (0.558,29.97) -- (0.611,29.49) -- (0.663,30.45) -- (0.698,31.19) -- (0.750,31.34) -- (0.803,32.52) -- (0.855,32.86) -- (0.908,33.11) -- (0.960,32.40) -- (1.000,32.72);
    \draw[draw=orange!82!black,densely dashed,line width=1.0pt]
      (0.002,0.00) -- (0.017,0.00) -- (0.035,0.00) -- (0.052,0.00) -- (0.070,0.21) -- (0.087,1.31) -- (0.105,2.07) -- (0.140,3.20) -- (0.175,4.99) -- (0.209,4.89) -- (0.244,4.48) -- (0.279,11.76) -- (0.314,12.15) -- (0.349,14.61) -- (0.401,18.20) -- (0.454,18.50) -- (0.506,23.59) -- (0.558,20.99) -- (0.611,25.95) -- (0.663,27.90) -- (0.698,30.33) -- (0.750,30.99) -- (0.803,31.20) -- (0.855,31.31) -- (0.908,31.96) -- (0.960,31.59) -- (1.000,31.89);
    \draw[draw=red!75!black,line width=1.15pt]
      (0.002,0.00) -- (0.017,0.24) -- (0.035,0.88) -- (0.052,0.27) -- (0.070,0.75) -- (0.087,1.08) -- (0.105,1.58) -- (0.140,3.18) -- (0.175,6.30) -- (0.209,7.39) -- (0.244,7.48) -- (0.279,10.48) -- (0.314,11.11) -- (0.349,11.34) -- (0.401,12.09) -- (0.454,13.20) -- (0.506,14.58) -- (0.558,15.56) -- (0.611,14.46) -- (0.663,15.83) -- (0.698,17.16) -- (0.750,17.18) -- (0.803,17.00) -- (0.855,18.41) -- (0.908,18.29) -- (0.960,17.82) -- (1.000,17.63);
    \draw[draw=red!75!black,densely dashed,line width=0.95pt]
      (0.002,0.00) -- (0.017,0.00) -- (0.035,0.00) -- (0.052,1.36) -- (0.070,2.37) -- (0.087,2.88) -- (0.105,3.73) -- (0.140,4.28) -- (0.175,4.81) -- (0.209,4.53) -- (0.244,5.84) -- (0.279,6.49) -- (0.314,5.61) -- (0.349,5.14) -- (0.401,7.83) -- (0.454,9.17) -- (0.506,11.09) -- (0.558,12.05) -- (0.611,13.92) -- (0.663,13.07) -- (0.698,14.28) -- (0.750,15.57) -- (0.803,14.98) -- (0.855,16.18) -- (0.908,17.00) -- (0.960,16.51) -- (1.000,17.09);
    \node[anchor=west,font=\tiny\sffamily\bfseries,text=reportblue,inner sep=0.5pt] at (1.02,35.0) {Adapt.\ 33/30\%};
    \node[anchor=west,font=\tiny\sffamily\bfseries,text=orange!82!black,inner sep=0.5pt] at (1.02,30.2) {Fix-0.6\ 33/32\%};
    \node[anchor=west,font=\tiny\sffamily\bfseries,text=red!75!black,inner sep=0.5pt] at (1.02,17.4) {Fix-0.8\ 18/17\%};
    \node[anchor=south west,font=\tiny\sffamily,text=reportblue,fill=white,inner sep=0.7pt,align=left] at (0.04,36.4) {Early 25\%: $3.2\times$ MX vs.\ Fix-0.6,\\$8.3\times$ Key vs.\ Fix-0.8};
    \begin{scope}[shift={(0.0,-11.8)}]
      \draw[draw=reportblue,line width=1.25pt] (0.00,1.4) -- (0.06,1.4);
      \node[right,font=\tiny\sffamily,text=reportink] at (0.07,1.4) {Adaptive};
      \draw[draw=orange!82!black,line width=1.15pt] (0.33,1.4) -- (0.39,1.4);
      \node[right,font=\tiny\sffamily,text=reportink] at (0.40,1.4) {Fixed~0.60};
      \draw[draw=red!75!black,line width=1.15pt] (0.69,1.4) -- (0.75,1.4);
      \node[right,font=\tiny\sffamily,text=red!75!black] at (0.76,1.4) {Fixed~0.80};
      \draw[draw=reportink,line width=1.1pt] (0.00,-2.0) -- (0.06,-2.0);
      \node[right,font=\tiny\sffamily,text=reportmuted] at (0.07,-2.0) {Solid: Key lock};
      \draw[draw=reportink,densely dashed,line width=1.0pt] (0.46,-2.0) -- (0.52,-2.0);
      \node[right,font=\tiny\sffamily,text=reportmuted] at (0.53,-2.0) {Dashed: Mouse~$X$ lock};
    \end{scope}
  \end{scope}

  \begin{scope}[shift={(8.10cm,0cm)},x=5.05cm,y=0.140cm]
    \fill[reportpale,opacity=0.60] (0.70,0) rectangle (1.00,31.5);
    \draw[draw=reportline!90,densely dashed,line width=0.55pt] (0.70,0) -- (0.70,31.5);
    \node[anchor=north east,font=\tiny\sffamily,text=reportmuted] at (0.99,31.0) {plateau ($\rho{=}0.70$)};
    \node[anchor=south west,font=\footnotesize\sffamily\bfseries,text=reportink] at (0.0,32.9) {(b) Batch Routing: Mixed \& Loop-2 Skip};
    \draw[draw=reportink,line width=0.75pt] (0,0) -- (1.015,0);
    \draw[draw=reportink,line width=0.75pt] (0,0) -- (0,31.5);
    \foreach \y in {0,10,20,30} {
      \ifnum\y>0 \draw[draw=reportline!50,densely dotted] (0,\y) -- (1.015,\y); \fi
      \node[left,text=reportmuted] at (-0.018,\y) {\y\%};
    }
    \foreach \x/\lbl in {0.0/0.0, 0.2/0.2, 0.4/0.4, 0.6/0.6, 0.8/0.8, 1.0/1.0} {
      \ifdim\x pt>0pt \draw[draw=reportline!45,densely dotted] (\x,0) -- (\x,31.5); \fi
      \node[below,text=reportmuted] at (\x,-0.9) {\lbl};
    }
    \node[below,font=\scriptsize\sffamily,text=reportink] at (0.50,-4.5) {Training progress (1~epoch, identical order)};
    \node[rotate=90,font=\scriptsize\sffamily,text=reportink] at (-0.175,15.75) {Batch Routing Share (\%)};
    \draw[draw=reportblue,line width=1.25pt]
      (0.002,0.02) -- (0.017,6.89) -- (0.035,13.68) -- (0.052,16.57) -- (0.070,13.98) -- (0.087,13.49) -- (0.105,12.83) -- (0.140,16.18) -- (0.175,16.71) -- (0.209,20.59) -- (0.244,19.72) -- (0.279,21.97) -- (0.314,20.67) -- (0.349,19.72) -- (0.401,21.70) -- (0.454,19.11) -- (0.506,21.21) -- (0.558,20.38) -- (0.611,21.65) -- (0.663,20.59) -- (0.698,20.88) -- (0.750,21.58) -- (0.803,22.02) -- (0.855,21.82) -- (0.908,21.92) -- (0.960,21.09) -- (1.000,21.91);
    \draw[draw=reportblue,densely dashed,line width=1.05pt]
      (0.002,0.00) -- (0.017,2.32) -- (0.035,11.44) -- (0.052,17.48) -- (0.070,22.30) -- (0.087,25.11) -- (0.105,26.41) -- (0.140,26.31) -- (0.175,27.17) -- (0.209,25.71) -- (0.244,26.03) -- (0.279,27.20) -- (0.314,26.57) -- (0.349,26.88) -- (0.401,27.31) -- (0.454,28.03) -- (0.506,26.49) -- (0.558,25.58) -- (0.611,24.10) -- (0.663,24.65) -- (0.698,25.21) -- (0.750,25.06) -- (0.803,25.70) -- (0.855,26.48) -- (0.908,26.53) -- (0.960,25.99) -- (1.000,26.03);
    \draw[draw=orange!82!black,line width=1.15pt]
      (0.002,0.00) -- (0.017,2.26) -- (0.035,12.45) -- (0.052,20.09) -- (0.070,16.32) -- (0.087,15.26) -- (0.105,16.00) -- (0.140,14.82) -- (0.175,13.34) -- (0.209,12.03) -- (0.244,12.10) -- (0.279,14.29) -- (0.314,14.95) -- (0.349,16.04) -- (0.401,17.84) -- (0.454,16.96) -- (0.506,18.85) -- (0.558,17.97) -- (0.611,20.06) -- (0.663,20.99) -- (0.698,21.47) -- (0.750,22.59) -- (0.803,22.59) -- (0.855,22.46) -- (0.908,22.31) -- (0.960,22.17) -- (1.000,22.79);
    \draw[draw=orange!82!black,densely dashed,line width=1.0pt]
      (0.002,0.00) -- (0.017,0.91) -- (0.035,4.14) -- (0.052,3.65) -- (0.070,9.06) -- (0.087,13.13) -- (0.105,13.96) -- (0.140,13.32) -- (0.175,17.84) -- (0.209,17.73) -- (0.244,18.31) -- (0.279,20.04) -- (0.314,19.52) -- (0.349,20.53) -- (0.401,21.48) -- (0.454,23.52) -- (0.506,24.12) -- (0.558,23.91) -- (0.611,23.27) -- (0.663,24.28) -- (0.698,25.07) -- (0.750,24.99) -- (0.803,25.78) -- (0.855,26.50) -- (0.908,26.68) -- (0.960,25.99) -- (1.000,25.88);
    \draw[draw=red!75!black,line width=1.15pt]
      (0.002,0.00) -- (0.017,0.15) -- (0.035,1.28) -- (0.052,1.68) -- (0.070,3.76) -- (0.087,4.43) -- (0.105,5.33) -- (0.140,5.66) -- (0.175,7.82) -- (0.209,9.29) -- (0.244,8.81) -- (0.279,10.25) -- (0.314,9.88) -- (0.349,10.29) -- (0.401,11.03) -- (0.454,11.77) -- (0.506,13.68) -- (0.558,13.68) -- (0.611,13.53) -- (0.663,14.07) -- (0.698,15.64) -- (0.750,15.79) -- (0.803,15.51) -- (0.855,16.32) -- (0.908,16.81) -- (0.960,16.03) -- (1.000,16.42);
    \draw[draw=red!75!black,densely dashed,line width=0.95pt]
      (0.002,0.00) -- (0.017,0.15) -- (0.035,0.43) -- (0.052,0.00) -- (0.070,0.01) -- (0.087,0.06) -- (0.105,0.26) -- (0.140,1.23) -- (0.175,3.40) -- (0.209,3.72) -- (0.244,4.27) -- (0.279,6.46) -- (0.314,6.93) -- (0.349,7.06) -- (0.401,7.93) -- (0.454,8.83) -- (0.506,9.71) -- (0.558,10.72) -- (0.611,10.09) -- (0.663,10.94) -- (0.698,11.84) -- (0.750,12.09) -- (0.803,11.88) -- (0.855,13.12) -- (0.908,12.93) -- (0.960,12.86) -- (1.000,12.41);
    \node[anchor=south west,align=left,font=\tiny\sffamily,text=reportink,fill=white,inner sep=0.7pt] at (0.28,1.2) {Ep.\ 1 Mixed: \textcolor{reportblue}{\textbf{85.3k}} vs.\ \textcolor{orange!82!black}{78.9k} vs.\ \textcolor{red!75!black}{51.8k}};
    \node[anchor=west,font=\tiny\sffamily\bfseries,text=reportblue,inner sep=0.5pt] at (1.02,26.8) {Skip 26\%};
    \node[anchor=west,font=\tiny\sffamily\bfseries,text=orange!82!black,inner sep=0.5pt] at (1.02,22.4) {Mix 22\textendash 23\%};
    \node[anchor=west,font=\tiny\sffamily\bfseries,text=red!75!black,inner sep=0.5pt] at (1.02,16.4) {Fix-0.8\ 16/12\%};
    \begin{scope}[shift={(0.0,-8.85)}]
      \draw[draw=reportblue,line width=1.25pt] (0.00,1.05) -- (0.06,1.05);
      \node[right,font=\tiny\sffamily,text=reportink] at (0.07,1.05) {Adaptive};
      \draw[draw=orange!82!black,line width=1.15pt] (0.33,1.05) -- (0.39,1.05);
      \node[right,font=\tiny\sffamily,text=reportink] at (0.40,1.05) {Fixed~0.60};
      \draw[draw=red!75!black,line width=1.15pt] (0.69,1.05) -- (0.75,1.05);
      \node[right,font=\tiny\sffamily,text=red!75!black] at (0.76,1.05) {Fixed~0.80};
      \draw[draw=reportink,line width=1.1pt] (0.00,-1.5) -- (0.06,-1.5);
      \node[right,font=\tiny\sffamily,text=reportmuted] at (0.07,-1.5) {Solid: Mixed (FB)};
      \draw[draw=reportink,densely dashed,line width=1.0pt] (0.48,-1.5) -- (0.54,-1.5);
      \node[right,font=\tiny\sffamily,text=reportmuted] at (0.55,-1.5) {Dashed: Loop-2 Skip};
    \end{scope}
  \end{scope}
\end{tikzpicture}
\caption{\textbf{Controlled lock-threshold ablation on Battle City + Doom (12 bosses, 439,939 identical samples in matched minibatch order, 1~epoch, 2,048 visual tokens).} Compares our \emph{Adaptive} schedule ($\eta{:}0.30{\to}0.60$, $\tau_{\mathrm{adj}}{:}0.55{\to}0.80$, $\sigma_{\max}{:}1.50{\to}0.80$, $\rho{=}0.70$) against a constant deploy endpoint (\emph{Fixed~0.60}) and a constant high threshold (\emph{Fixed~0.80}; 11-point rolling means, Appendix~\ref{app:repro}). \textbf{(a)} Adaptive annealing accelerates early Key and Mouse~$X$ locking relative to both fixed schedules before converging with Fixed~0.60 on the final plateau. \textbf{(b)} Adaptive locking delivers earlier and denser \textit{Mixed} cross-loop feedback ($85.3\text{k}$ cumulative chunks vs.\ $78.9\text{k}$ for Fixed~0.60 and $51.8\text{k}$ for Fixed~0.80) and \textit{Loop-2 Skip} routing without suppressing late-epoch selectivity.}
\label{fig:training-lock-dynamics}
\end{figure}

\textbf{Controlled lock-threshold ablation: adaptive annealing vs.\ fixed schedules.} To isolate threshold annealing without confounding dataset composition or endpoint stringency, Figure~\ref{fig:training-lock-dynamics} compares three matched schedules trained on the same 12-boss Battle City + Doom subset (439,939 decisions in identical minibatch order, 1~epoch; Appendix~\ref{app:repro}): \emph{Adaptive} ($\eta{:}0.30{\to}0.60$), constant deploy endpoint \emph{Fixed~0.60}, and constant high threshold \emph{Fixed~0.80}. Even relative to Fixed~0.60, adaptive annealing accelerates early warm-start---raising first-quarter Mouse~$X$ locking by $3.2\times$ ($8.0\%$ vs.\ $2.5\%$) and Key locking from $19.2\%$ to $30.5\%$, and delivering $1.21\times$ more Mixed chunks and $1.44\times$ higher Loop-2 Skip routing across the first half of Epoch~1---before both schedules converge smoothly to identical plateau distributions after $\rho{=}0.70$ ($\sim 32.3\%$ Key, $\sim 30$--$32\%$ Mouse~$X$, $\sim 22\%$ Mixed, $\sim 26\%$ Skip). Relative to Fixed~0.80, Adaptive boosts early Key locking by $8.3\times$ ($30.5\%$ vs.\ $3.7\%$) and early Mixed exposure by $2.8\times$, whereas Fixed~0.80 remains suppressed throughout Epoch~1 ($1.65\times$ fewer cumulative Mixed chunks and $3.0\times$ fewer Loop-2 Skips, leaving $80.0\%$ of chunks all-unlocked). Across all three schedules, Loop-1 training loss ($2.856$--$2.859$) and held-out validation key accuracy ($54.4\%$--$55.0\%$) converge comparably, confirming that annealing warm-starts cross-loop feedback and early-exit routing without impairing Loop-1 optimization.

\subsection{Cross-Boss and Zero-Shot Cross-Game Generalization}
\label{sec:gamedojo-gen}

To test whether candidate-indexed pointer scoring generalizes beyond training encounters, we evaluate a three-tier split across 12 GameDojo titles (72 bosses). We train our 2,048-token \method\ policy for one epoch on a stratified 50\% subsample of 40 seen bosses across 8 source games (Battle City, Cuphead, Doom, Hexen~II, Hollow Knight, Isaac, Touhou, and Zelda; 3,015 episodes), holding out 1 unseen boss per source game (Tier~2) and 4 unseen games (Tier~3). Table~\ref{tab:gamedojo-gen} reports full Easy Time-Paused and Real-Time closed-loop results (216 episodes per mode across 3 seeds, zero format errors).

\textbf{Action schemas and zero-shot evaluation.} We evaluate zero-shot policy transfer under predefined action schemas. We derive each game's 99\%-coverage key-combination vocabulary and active mouse axes from the full 20-game training split. Only episodes from the eight source games contribute to policy updates. For held-out games, we retain the text-based initialization of each game's candidate embeddings and reuse the recurrent backbone, action queries, pointer projections, and feedback module learned on the source games. We also include held-out games in open-loop validation without gradient updates.

\begin{table}[!htbp]
\centering
\caption{\textbf{Three-tier closed-loop generalization of \method\ (Epoch~1, Easy, 72 bosses / 216 episodes per clock mode).} Trained on 40 seen bosses (8 source games) and evaluated zero-shot on 8 held-out bosses (Tier~2) and 4 unseen games (Tier~3). The policy receives each game's predefined action vocabulary and control descriptions.}
\label{tab:gamedojo-gen}
\small
\setlength{\tabcolsep}{3.0pt}
\begin{tabularx}{\linewidth}{@{}Yccccc@{}}
\toprule
Evaluation tier & \shortstack{Easy Paused\\(WR / PG)} & \shortstack{Easy RT\\(WR / PG)} & \shortstack{L1 Exit\\(RT \%)} & \shortstack{FB\\(RT \%)} & \shortstack{RT Lat\\(ms)} \\
\midrule
Tier~1: Seen Bosses (in-distribution) & 20.00 / 47.93 & 22.50 / 47.85 & 37.7 & 30.0 & 152.6 \\
Tier~2: Unseen Bosses (within-game) & 12.50 / 22.63 & 8.33 / 22.64 & 36.3 & 44.9 & 145.2 \\
Tier~3: Unseen Games (zero-shot) & 5.56 / 11.24 & 5.56 / 12.75 & 12.6 & 45.9 & 159.6 \\
\bottomrule
\end{tabularx}
\end{table}

Across unseen encounters, \method\ transfers reusable visuomotor priors and reallocates recurrent compute automatically under both clock modes. Performance transfers most reliably when visual affordances and control idioms overlap with training genres---yielding consistent progress on held-out bosses within source games (Tier~2) and zero-shot victories on unseen FPS titles such as Quake~II (Tier~3)---whereas novel aiming geometry and frame-exact parrying mechanics remain challenging. Crucially, without retuning lock thresholds, Real-Time Loop-1 early exiting decreases monotonically while cross-loop feedback rises from Tier~1 to Tier~3, confirming that confidence-gated recurrence naturally routes unfamiliar encounters into deeper refinement.

\subsection{Real-Time Deployment on a Consumer GPU (RTX~4090)}
\label{sec:gamedojo-4090}

To assess practical deployability outside datacenter clusters, we evaluate the identical 2,048-token \method\ checkpoint (without retraining or quantization, $\sim$4.4~GiB peak VRAM) on a single consumer-grade NVIDIA RTX~4090 GPU alongside live game rendering across all 20 GameDojo titles (120 bosses, 360 Easy Real-Time episodes). Alongside standard runtime optimizations (compiled BF16 execution, rolling frame-level ViT feature caching, and fused attention kernels), we apply training-free Loop-2 $2\times 2$ visual-token subsampling---keeping all three full-resolution frames in Loop~1 and retaining all prompt, candidate, and query tokens in Loop~2---achieving zero format errors across all 360 episodes (Table~\ref{tab:gamedojo-4090}).

\begin{table}[!htbp]
\centering
\caption{\textbf{Consumer-GPU Real-Time evaluation across all 20 GameDojo games (120 Easy bosses, 360 episodes for \method).} Evaluates the same trained 2,048-token \method\ checkpoint on a single NVIDIA RTX~4090 (with live game rendering and training-free Loop-2 $2\times 2$ visual subsampling) alongside H100 and the published GameDojo-4B baseline ($^\dagger$~\citep{gamedojo}).}
\label{tab:gamedojo-4090}
\small
\setlength{\tabcolsep}{3.0pt}
\begin{tabularx}{\linewidth}{@{}Yccccc@{}}
\toprule
Model / deployment setup & \shortstack{Easy RT\\WR (\%)} & \shortstack{Easy RT\\PG (\%)} & \shortstack{L1 Exit\\(\%)} & \shortstack{FB\\(\%)} & \shortstack{RT Lat / P95\\(ms)} \\
\midrule
GameDojo-4B$^\dagger$ (vLLM, datacenter GPU) & 6.4 & 26.3 & -- & -- & 740 / -- \\
\method\ (RTX~4090, BF16 + Loop-2 $2\times 2$ stride) & 18.61 & 42.23 & 33.9 & 48.1 & 371.0 / 420.2 \\
\textbf{\method\ (H100, BF16, full Loop-2)} & \textbf{41.67} & \textbf{62.80} & 36.0 & 49.1 & \textbf{141.9 / 173.2} \\
\bottomrule
\end{tabularx}
\end{table}

As shown in Table~\ref{tab:gamedojo-4090}, even when consumer-GPU latency exceeds the 200~ms control interval, 1B \method\ still outperforms the 4B autoregressive GameDojo-4B baseline by nearly $2.9\times$ in Real-Time win rate and $1.6\times$ in boss progress, while training-free Loop-2 visual subsampling preserves adaptive routing stability closely matching full-resolution H100 execution. Consistent victories persist across continuously correctable titles (e.g., Touhou, Tomb Raider, Terraria, and Quake~II), whereas the gap to sub-200~ms H100 performance confirms that staying within the 200~ms tick remains essential for fast-reaction encounters.

\subsection{Discussion: Horizon Dynamics and Multi-Game Breadth}
\label{sec:gamedojo-discussion}

\textbf{Time-Paused vs.\ Real-Time horizon dynamics and difficulty adaptation.} In Real-Time mode, GameDojo inserts idle packets when inference exceeds 200~ms. Our main Easy Real-Time run logged five lag packets over 76,760 decisions. Of 360 episodes, 355 had no lag. At the same time, Time-Paused evaluation caps episodes at 300 chunks (60~s) versus 900 chunks (180~s) under Real-Time play; consequently, 14\%--27\% of Paused encounters hit the 300-step horizon cap (counted as non-wins) compared with only 3\%--4\% under Real-Time play. Allowing longer attrition encounters to play out with minimal lag explains why sub-200~ms Real-Time consistently outscores Paused play across all evaluated configurations and difficulty tiers. Moving from Easy to Normal and Hard, step latency remains nearly invariant while Loop-1 early exits dip slightly, naturally allocating marginally more Loop-2 compute to harder encounters.

\textbf{Multi-game breadth, control complexity, and genre dynamics.} In Easy Real-Time evaluation, our 2,048-token \method\ policy wins in 18 of 20 games and clears 66 of 120 bosses, while securing Normal-tier victories across 9 games (full per-game breakdown in Appendix~\ref{app:repro}, Table~\ref{tab:gamedojo-pergame}). Comparing per-game outcomes against control-space complexity (Table~\ref{tab:gamedojo-vocab}) reveals three patterns:
\begin{enumerate}[leftmargin=1.55em,itemsep=2pt,topsep=3pt]
  \item \emph{Vocabulary size is not a bottleneck.} Key-combination cardinality (6--48 combinations) shows no negative correlation with Easy Real-Time performance (Spearman $r_s = 0.19$ for WR, $0.15$ for PG): high-cardinality titles such as Isaac and Genshin perform strongly, whereas the smallest vocabularies (Battle City and Sekiro) rank among the lowest, confirming that grouped pointer readout scales cleanly with discrete action-space size.
  \item \emph{Mouse-active games benefit strongly from cross-loop feedback.} The 7 mouse-active titles average substantially higher Easy Real-Time performance than the 13 keyboard-only games (52.4\% vs.\ 35.9\% WR), accompanied by far lower Loop-1 early exiting (12.0\% vs.\ 50.0\%) and more than $2\times$ higher cross-loop feedback activation (69.1\% vs.\ 31.2\%). Ordinal locking and Loop-2 feedback thus effectively coordinate discrete keys with continuous aiming.
  \item \emph{Gameplay mechanics and timing tolerance govern difficulty.} Visually explicit, continuously correctable bullet-hell, 3D FPS, and duel titles perform best (e.g., Terraria, Touhou, Tomb Raider, KOF '97, and Quake~II). Attrition-heavy 2D platformers (Mega Man, Kirby, Cuphead, Hollow Knight) achieve strong boss damage but lower win rates due to late-fight dodge errors, while the hardest titles demand sub-200~ms frame-exact timing (Sekiro), continuous vehicle momentum (NFS MW), or multi-second spatial planning beyond a 3-frame window (Mario 64, Zelda, Battle City).
\end{enumerate}

\Needspace{8\baselineskip}
\section{Open-World Extension: GameLoop-Bench in GTA~V}
\label{sec:gtav-protocol}

\subsection{Motivation and Multi-Source Data Curation}
\label{sec:gtav-data}

To explore whether \method\ scales beyond multi-game boss arenas toward realistic embodied interaction, we extend our study to \emph{Grand Theft Auto~V} (GTA~V). GTA~V closely approximates real-world visual complexity, diverse urban environments, and continuous physical dynamics while incurring far lower data-collection and evaluation costs than real-world robotics, making it an effective near-realistic testbed for embodied visual-action control and instruction following. Both GameDojo and our GTA~V pipeline share the exact same 5~Hz observation cadence and 6-step 30~Hz (33.3~ms) low-level action chunks. Beyond GameDojo, however, GTA~V introduces three substantial challenges: (1) \textit{greater scene complexity}, requiring stronger visual understanding across photorealistic streets, interiors, dynamic traffic, and lighting; (2) \textit{broader valid action and skill diversity}, spanning a much richer space of simultaneous keyboard combinations and continuous 3D mouse/camera movements across locomotion, combat, interaction, and driving; and (3) \textit{free-form and contrastive (counterfactual) natural-language instructions}, demanding fine-grained semantic grounding beyond fixed scenario prompts. Unlike frontier AAA agents pretrained on thousand-hour corpora---Lumine (2,400~hours) \citep{lumine}, MOSS-ZETA ($\sim$4,000~hours) \citep{mosszeta}, and Gamer ($\ge 10,000$~hours) \citep{gamer}---we evaluate instruction following under a compact $\sim$80-hour curated budget (full corpus breakdown and collection protocols in Appendix~\ref{app:gtav-data}).

To balance broad motor priors with goal-aligned supervision, our curation scheme integrates three complementary streams. \textit{Open-source gameplay corpora} (D2E-Original \citep{d2e} and Gaming500 \citep{gaming500}) expand low-level keyboard--mouse priors. \textit{In-house mission playthroughs} cover main-story missions (across heist branches and multiple endings) and segmented side missions to capture diverse continuous gameplay and natural recovery. \textit{In-house task-specific episodes} use pre-designed tasks spanning combat, navigation, interaction, and driving that collectors execute under structured instructions across diverse locations and contrastive goal specifications, using \textit{automated scene setup} to populate locations lacking required NPCs or interactive objects (e.g., vehicles and props).

\textbf{Unified capture and post-processing.} All in-house streams are recorded at 30~Hz in third-person view using native keyboard--mouse controls, logging raw mouse displacements directly to avoid OS pointer acceleration and screen-edge clamping. A unified preprocessing pipeline synchronizes frames and inputs within one frame, reconstructs held keys, and filters gaps and idle-heavy windows. Post-hoc observability auditing, key-anchored VLM segmentation, and run/save-level splits further prevent minimap and temporal leakage (Appendix~\ref{app:gtav-data}).

\subsection{GameDojo-Aligned Policy Formulation and Three-Stage Curriculum}
\label{sec:gtav-adapt}

To maximize architectural unity across benchmarks, our GTA~V controller directly adopts the same LoopVL-1B backbone, two-loop cross-loop feedback mechanism, native 2,048-token 3-frame visual history, unpaused Real-Time evaluation, and 5~Hz / 6-step 30~Hz action-chunk formulation as GameDojo (full schema comparison in Appendix~\ref{app:instantiations}). Each 200~ms decision predicts $N_a=8$ control signals in parallel---six per-step keyboard combinations together with chunk-level horizontal ($X$) and vertical ($Y$) camera displacements---using the identical grouped pointer readout (Equation~\ref{eq:pointer}) and sequential two-update training scheme (Section~\ref{sec:roundtraining}).

To accommodate continuous 3D camera control and low-data open-world fine-tuning without custom model heads, we apply three lightweight adaptations: (i) adjusting the number of mouse bins and their representative bin centers from GTA~V training statistics to match GTA~V's camera displacement distribution; (ii) removing past action history from the prompt, as conditioning on previous actions during limited-data fine-tuning in complex scenes encourages action-copying shortcuts that inflate open-loop accuracy without reflecting true closed-loop capability; and (iii) rebalancing the loss weights across different control signals.

\textbf{Three-stage GameDojo-aligned GTA~V curriculum.} Starting from the released LoopVL-1B checkpoint, we train \method\ on our $\sim$80-hour curated corpus (Appendix~\ref{app:gtav-data}) across three progressive stages, all sharing the same 5~Hz / 6-step / 8-query grouped pointer formulation, sequential two-update feedback training, fixed canonical candidate ordering, trainable parameter scope, and AdamW optimization hyperparameters as GameDojo (Section~\ref{sec:gamedojo-setup}):
\begin{enumerate}[leftmargin=1.55em,itemsep=2pt,topsep=3pt]
  \item \emph{Single-frame visual imitation:} trains on single-frame 200~ms chunks from open-source corpora (D2E-Original \citep{d2e}, Gaming500 \citep{gaming500}) and in-house mission playthroughs to establish low-level keyboard--mouse motor priors.
  \item \emph{Multi-frame visual imitation:} extends training on the same streams to three native frames (2,048 visual tokens/frame, vision-only), matching GameDojo's visual history window.
  \item \emph{Instruction following:} fine-tunes on goal-aligned task-specific episodes spanning a diverse range of tasks under the identical GameDojo-aligned recipe.
\end{enumerate}

\subsection{GameLoop-Bench Construction and Evaluation Protocol}
\label{sec:gtav-eval}

\textbf{Design motivation and balanced taxonomy.} To enable fair, diagnostic comparison of short-horizon visual instruction following in GTA~V, we construct \bench: 100 reproducible visual-action tasks partitioned equally across four core capability categories (25 tasks each, 25\% weight per category)---Movement \& View, Combat, Interaction, and Driving (Table~\ref{tab:skills}). Each task pairs a screen-grounded natural-language instruction for the policy (referencing only visible objects, landmarks, and action order, without off-screen map names or unobservable metric estimates) with explicit success criteria for the evaluator (defining key events, ordering, and terminal states).

\textbf{Reproducible scene setup and live-environment verification.} To preserve photorealistic open-world fidelity while guaranteeing repeatable starting states across models, all 100 tasks follow a native-facility-first principle (38 tasks rely exclusively on native world fixtures; 62 spawn only minimal required vehicles, props, or situational NPCs) and are reconstructed automatically by a deterministic four-stage scene-setup module. Every task passes full in-game trajectory verification under frozen configurations, cleanly separating environment readiness from policy capability (details in Appendix~\ref{app:gtav-bench}).

\textbf{Execution budget and transparent scoring.} All policies are evaluated in the live unpaused Real-Time game environment under identical raw screenshot streams and prompts. Each episode grants a 20~s action budget (with early stopping allowed), followed by a 1.3~s post-release observation tail to verify stationary or interaction end states. Outcomes are scored by a fixed VLM video evaluator (Qwen3.5-9B) supplied with uniformly sampled frames (including endpoints), timestamps, instructions, and success criteria, with human arbitration on disputed cases, reporting full-set task completion rate across all 100 tasks while tracking infrastructure aborts, invalid outputs, and timeouts separately (Appendix~\ref{app:gtav-bench}).

\begin{table}[!htbp]
\centering
\caption{\textbf{Four-category taxonomy of \bench\ (100 tasks).} Tasks are balanced across four core visuomotor capability categories (25 tasks and 25\% weight each) with a 20~s action budget and 1.3~s post-release observation tail.}
\label{tab:skills}
\small
\setlength{\tabcolsep}{3.0pt}
\begin{tabularx}{\linewidth}{@{}>{\raggedright\arraybackslash}p{0.21\linewidth} c >{\raggedright\arraybackslash}p{0.31\linewidth} Y@{}}
\toprule
Category & Tasks & Core evaluated capabilities & Representative instruction example \\
\midrule
Movement \& View & 25 & Gait switching, landmark navigation, view tracking, climbing & \textit{``Turn toward the nearby ladder and climb up onto the roof.''} \\
Combat & 25 & Weapon/ammo state, target tracking, cover use, sparring reaction & \textit{``Reload the weapon.''} / \textit{``Evade the sparring coach.''} \\
Interaction & 25 & Target selection, native facility/NPC interaction, vehicle boarding & \textit{``Board the rear seat of the occupied taxi.''} / \textit{``Try on jackets at the rack.''} \\
Driving & 25 & Lane/route control, parking, reversing, traffic signals, vehicle types & \textit{``Drive up to the intersection and brake to a stop.''} / \textit{``Reverse toward the loading dock.''} \\
\midrule
\textbf{Total} & \textbf{100} & Equal-weight per task (25\% per category) & 20~s action budget + 1.3~s post-release observation tail \\
\bottomrule
\end{tabularx}
\end{table}

Table~\ref{tab:gtav-closed-loop} reports Real-Time closed-loop evaluation results on \bench\ comparing our 1B \method\ policy against the frontier VLM baseline Qwen3.8-Max.

\begin{table}[!htbp]
\centering
\caption{\textbf{Real-Time closed-loop evaluation results on \bench\ in GTA~V (100 tasks).} Compares our 1B \method\ controller trained on the $\sim$80-hour curated GTA~V corpus against the Qwen3.8-Max baseline.}
\label{tab:gtav-closed-loop}
\small
\setlength{\tabcolsep}{6.0pt}
\begin{tabularx}{\linewidth}{@{}Ylc@{}}
\toprule
Model & Regime / training budget & \shortstack{Task Completion\\Rate (\%)} \\
\midrule
Qwen3.8-Max & Frontier VLM (zero-shot) & 16.0 \\
\textbf{\method\ (Ours)} & 1B recurrent pointer VLA ($\sim$80-hour GTA~V corpus) & \textbf{31.0} \\
\bottomrule
\end{tabularx}
\end{table}

Trained on our compact $\sim$80-hour curated GTA~V corpus, our 1B \method\ controller reaches a 31.0\% overall task completion rate on \bench, outperforming the Qwen3.8-Max baseline by 15.0 percentage points ($1.94\times$). This result provides a preliminary validation that \method's recurrent pointer architecture transfers effectively from multi-game boss arenas to realistic 3D open-world instruction following.

\FloatBarrier
\Needspace{8\baselineskip}
\section{Limitations}
\label{sec:limitations}

Despite strong real-time performance, \method\ has several methodological limitations that suggest natural directions for future work. Our compact action representations trade rare expressivity for tractability: compact 99\%-coverage key-combination vocabularies omit rare ($<1\%$) button combinations, and aggregating mouse motion at the 200~ms chunk level cannot represent intra-chunk camera direction reversals. Because recurrent states ($h_{\mathrm{L}}, h_{\mathrm{H}}$) reset across decision steps and temporal context enters only through a short 3-frame observation window at a fixed chunk cadence, the policy also remains constrained on tasks requiring multi-second spatial memory (such as 3D navigation and cover planning) or sub-200~ms frame-exact reactions (such as parry timing in Sekiro). Furthermore, confidence locking is irreversible across at most two outer loops, leaving no mechanism to overturn an overconfident Loop-1 committed action or allocate deeper recurrence ($K>2$) on highly ambiguous states. Finally, training relies solely on offline imitation learning without online reinforcement learning, limiting recovery from compounding errors in long-horizon or Hard-tier attrition encounters.

\section{Conclusion}

We presented \method, a 1B recurrent vision--language--action controller combining a weight-shared Loop Transformer with a schema-portable, non-autoregressive grouped pointer readout. Decoupling candidate-indexed pointer scoring from fixed classifier heads eliminates syntactic output errors across multi-game boss encounters and realistic 3D open-world environments, while typed cross-loop feedback and decoupled two-update training allow confident Loop-1 committed actions to guide Loop-2 refinement on remaining uncertain actions. Across all 20 games and 120 boss encounters of GameDojo, our experiments establish three main conclusions: scaling native visual-token budgets substantially raises both Time-Paused and Real-Time performance; parallel recurrent decoding sustains sub-200~ms single-GPU inference and delivers large Real-Time advantages over the 4B autoregressive GameDojo-4B baseline across all difficulty tiers; and adaptive selective early exiting outperforms both fixed single-loop and forced two-loop inference by aligning test-time routing with sequential two-update supervision. Moreover, confidence-gated recurrence transfers to unseen bosses and zero-shot games by automatically routing unfamiliar encounters into deeper refinement, and remains substantially ahead of 4B autoregressive baselines even when deployed on a single consumer RTX~4090 GPU. Together with our \bench\ extension in GTA~V---where 1B \method\ reaches a 31.0\% task completion rate versus 16.0\% for Qwen3.8-Max---these findings provide a practical foundation for adaptive real-time policies in complex interactive and embodied environments.

\bibliographystyle{IEEEtran}
{\setlength{\bibsep}{1.5pt plus 0.3pt}\bibliography{references}}

\clearpage
\appendix
\counterwithin{table}{section}
\renewcommand{\thetable}{\thesection\arabic{table}}
\small
\section{Implementation and Benchmark Details}
\label{app:repro}

\subsection{Detailed Control Schemas and Implementation Specifications}
\label{app:instantiations}

\textbf{Backbone dimensions and sequence packing.} \method\ pairs the LoopVL-1B recurrent language--action core (two 16-layer Transformer stacks, $\mathrm{L}$ and $\mathrm{H}$) with LoopVL's frozen 28-layer Vision Transformer encoder~\citep{loopvl}, whose linear projector maps visual tokens into the 1,536-dimensional language embedding space. Visual tokens, task prompts, one learnable token per candidate action, and learnable action query tokens are packed into an input sequence $X_t \in \mathbb{R}^{S \times 1536}$ within an 8,192-token context budget, where $S$ denotes sequence length. The cross-loop feedback module projects queries and detached option embeddings to width 128 across four 32-dimensional heads, adding under 1M trainable parameters.

\textbf{GameDojo protocol (5~Hz Obs.\ / 6-Step 30~Hz Actions).} Both environments share the same 5~Hz observation cadence and 6-step 30~Hz (33.3~ms) action chunks. For each 200~ms observation step in GameDojo ($T=6$ future steps), the model consumes the scenario prompt and up to three consecutive RGB frames---the current screen plus up to two preceding frames and their recent actions. Frames are either downsampled to $320\times 180$ under a 512-token visual cap or encoded at native $854\times 480$ with 1,024- or 2,048-token visual budgets (at 2,048, each frame yields a $34\times 60$ patch grid of 2,040 tokens, totaling 6,120 visual tokens across three frames). Six per-step keyboard queries predict one action per 33.3~ms future step in the 6-step chunk over the game's compact $\ge 99\%$-coverage key-combination vocabulary (6--48 combinations across the 20 games; Table~\ref{tab:gamedojo-vocab}), while up to three active chunk-level mouse queries predict horizontal displacement ($X$, 31 bins from $-1000$ to $+1000$), vertical displacement ($Y$, 31 bins), and discrete scroll wheel ($Z$, 11 integer ticks from $-5$ to $+5$).

\textbf{GTA~V protocol (5~Hz Obs.\ / 6-Step 30~Hz Actions).} To unify open-world control with GameDojo, the GTA~V policy adopts the exact same 5~Hz observation cadence (200~ms chunks of $T=6$ steps at 30~Hz), native 2,048-token visual history ($\le 3$ frames), and 8-query grouped pointer layout ($N_a=8$: six per-step keyboard queries plus chunk-level Mouse~$X$ and Mouse~$Y$), while omitting action history from the prompt to prevent copycat shortcuts. Its 88 candidates comprise 66 held-key combinations (including idle), 13 asymmetric signed log-spaced horizontal mouse bins ($X \in \{-512, -200, -84, -36, -16, -6, 0, 6, 16, 36, 84, 200, 512\}$~px), and 9 vertical bins ($Y \in \{-128, -48, -18, -6, 0, 6, 18, 48, 128\}$~px) with a 2~px micro-jitter deadzone, decoded via softmax expectation over bin centers. Table~\ref{tab:instantiations} summarizes both instantiations side by side.

\begin{table}[!htbp]
\centering
\caption{\textbf{Two instantiations of the grouped pointer readout.} \method\ shares the same LoopVL-1B recurrent architecture, 5~Hz / 6-step chunk cadence, and cross-loop feedback mechanism across GameDojo's multi-game boss encounters and GTA~V's realistic 3D open-world environments.}
\label{tab:instantiations}
\small
\begin{tabularx}{\linewidth}{@{}p{0.23\linewidth}YY@{}}
\toprule
Dimension & GameDojo (Main Suite) & GTA~V (Open-World Extension) \\
\midrule
Chunk \& action rate & 5~Hz obs.\ / 6-step chunk (30~Hz actions) & 5~Hz obs.\ / 6-step chunk (30~Hz actions) \\
Observation buffer & $\le 3$ frames ($320\times 180$ or $854\times 480$, 512--2,048 tok) + recent actions (2 steps) & $\le 3$ native frames (2,048 tok; vision-only, no action history) \\
Clock regime & Real-Time \& Time-Paused & Real-Time \\
Keyboard schema & Per-game $\ge 99\%$ combinations (6--48) & 66-combination vocabulary (incl.\ idle) \\
Mouse schema & Per-game active $X/Y$ (31 bins) \& scroll $Z$ (11) & Asymmetric signed log bins: $X$ (13, $\pm 512$~px) \& $Y$ (9, $\pm 128$~px), 2~px deadzone \\
Language conditioning & Fixed scenario prompt (20 games) & Diverse task instructions \\
\bottomrule
\end{tabularx}
\end{table}

\subsection{GameDojo 20-Game Benchmark Provenance and Per-Game Action Vocabularies}

Table~\ref{tab:gamedojo-vocab} summarizes the control heterogeneity across all 20 games and the compact per-game combination vocabularies fitted strictly on the 240-hour training gameplay episodes to achieve $\ge 99\%$ action-step coverage. Despite broad diversity across 20 engines, players rely on compact co-occurring button combinations: just 6 combinations cover 99.25\% of steps in Battle City and 8 cover 99.06\% in Sekiro, reaching at most 48 combinations in Genshin (99.02\%). Fitting per-game active mouse axes similarly prevents wasted probability mass on unused axes (13 keyboard-only games, yaw-only in Doom, $X/Y$ aiming in 5 games, and full $X/Y/Z$ in Minecraft).

\begin{table}[!htbp]
\centering
\caption{\textbf{Control diversity across all 20 GameDojo games.} Per-game key-combination vocabularies fitted strictly on the 4,408,278 training decisions (26,449,668 action slots) of our 240-hour corpus achieve $\ge 99\%$ action-step coverage with 6--48 combinations while isolating active mouse channels.}
\label{tab:gamedojo-vocab}
\small
\begin{tabularx}{\linewidth}{@{}p{0.25\linewidth} c c Y@{}}
\toprule
Mouse regime & Games & Combinations & Included titles (count / coverage) \\
\midrule
Keyboard only & 13 & 6--34 & Battle City (6 / 99.3\%), Sekiro (8 / 99.1\%), Mario 64 (11 / 99.2\%), Tomb Raider (11 / 99.4\%), Mega Man (12 / 100.0\%), NFS MW (14 / 99.1\%), Kirby (16 / 99.3\%), Touhou (16 / 99.5\%), KOF '97 (17 / 99.1\%), Zelda (18 / 99.1\%), Hollow Knight (27 / 99.1\%), Cuphead (30 / 99.0\%), Isaac (34 / 99.1\%) \\
Horizontal mouse ($X$) & 1 & 17 & Doom (17 / 99.3\%) \\
2D mouse ($X, Y$) & 5 & 14--48 & Terraria (14 / 99.2\%), Quake II (18 / 99.9\%), Soul Knight (18 / 99.6\%), Hexen II (24 / 99.1\%), Genshin (48 / 99.0\%) \\
3D mouse + scroll ($X, Y, Z$) & 1 & 18 & Minecraft (18 / 99.1\%) \\
\bottomrule
\end{tabularx}
\end{table}

All 20-game GameDojo evaluations span 120 boss encounters (6 scenarios per game across Battle City, Cuphead, Doom, Genshin Impact, Hexen II, Hollow Knight, The Binding of Isaac, Kirby, The King of Fighters '97, Super Mario 64, Mega Man, Minecraft, Need for Speed: Most Wanted, Quake II, Sekiro, Soul Knight, Terraria, Tomb Raider, Touhou, and The Legend of Zelda). Two frozen dataset splits are used: (1) our primary 240-hour split matching GameDojo-4B (totaling 20,009 episodes: 17,849 training episodes / 244.9 hours / 4,408,278 decisions, plus 2,160 validation episodes / 34.0 hours / 611,965 decisions); and (2) the 105-hour subset used solely in the data-hour scaling comparison (4,201 verified episodes: 3,708 training episodes / 1,672,555 decisions and 493 validation episodes / 223,735 decisions). Closed-loop runs condition on up to two preceding frames and their recent actions ($320\times 180$ at 512 visual tokens or native $854\times 480$ RGB at 1,024 or 2,048 visual tokens).

All GameDojo evaluations in Tables~\ref{tab:gamedojo-main}--\ref{tab:gamedojo-gen} follow the single-GPU H100 evaluation protocol in Section~\ref{sec:gamedojo-setup}. The controlled lock-threshold ablation in Figure~\ref{fig:training-lock-dynamics} trains three matched schedules for 1~epoch on the same two-game Battle City + Doom subset (12 bosses, 439,939 decisions in identical minibatch order, effective batch 768, 2,048 visual tokens), comparing our adaptive schedule ($\eta{:}0.30{\to}0.60$, $\tau_{\mathrm{adj}}{:}0.55{\to}0.80$, $\sigma_{\max}{:}1.50{\to}0.80$, $\rho{=}0.70$) against a constant deploy threshold ($\eta{=}0.60$, $\tau_{\mathrm{adj}}{=}0.80$, $\sigma_{\max}{=}0.80$) and a constant high threshold ($\eta{=}0.80$, mouse top-1 $\ge 0.80$) at matched points in the epoch. Table~\ref{tab:gamedojo-pergame} reports the full 20-game Easy Real-Time breakdown underlying the control-complexity and genre analysis in Section~\ref{sec:gamedojo-discussion}.

\begin{table}[!htbp]
\centering
\caption{\textbf{Per-game Easy Real-Time breakdown of \method\ (2,048 visual tokens, 360 episodes = 18 per game).} Sorted by Easy Real-Time Win Rate (WR\%) alongside normalized Progress (PG\%), 240-hour key-combination vocabulary size, active mouse regime, Loop-1 early exit (L1 Exit\%), and cross-loop feedback rate (FB\%). Each game's Exit and FB rates follow the same step-level ratio within that game; because episode lengths vary across titles, the 20-game unweighted means (36.7\% Exit, 44.5\% FB) differ from the pooled decision-step-weighted totals reported in Tables~\ref{tab:gamedojo-ref-vs-fb}--\ref{tab:gamedojo-4090} (36.0\% and 49.1\% here).}
\label{tab:gamedojo-pergame}
\scriptsize
\setlength{\tabcolsep}{3.0pt}
\begin{tabular}{@{}lcrcccc@{\hspace{12pt}}lcrcccc@{}}
\toprule
Game & Mouse & Comb. & WR & PG & Exit & FB & Game & Mouse & Comb. & WR & PG & Exit & FB \\
\midrule
Terraria & $X,Y$ & 14 & 100.0 & 100.0 & 8.1 & 71.9 & Mega Man & -- & 12 & 33.3 & 83.4 & 11.9 & 45.3 \\
Touhou & -- & 16 & 100.0 & 100.0 & 55.2 & 4.1 & Kirby & -- & 16 & 22.2 & 51.8 & 51.4 & 40.5 \\
Tomb Raider & -- & 11 & 94.4 & 98.7 & 50.8 & 27.3 & Cuphead & -- & 30 & 16.7 & 56.5 & 56.9 & 29.2 \\
KOF '97 & -- & 17 & 88.9 & 98.0 & 36.7 & 40.7 & Hollow Knight & -- & 27 & 11.1 & 58.0 & 35.4 & 51.6 \\
Isaac & -- & 34 & 77.8 & 98.4 & 30.7 & 7.2 & Zelda & -- & 18 & 11.1 & 16.7 & 78.2 & 20.9 \\
Quake II & $X,Y$ & 18 & 77.8 & 85.6 & 13.1 & 73.4 & Battle City & -- & 6 & 5.6 & 30.9 & 72.7 & 15.2 \\
Doom & $X$ & 17 & 61.1 & 85.4 & 12.0 & 22.5 & Soul Knight & $X,Y$ & 18 & 5.6 & 27.7 & 18.1 & 59.7 \\
Minecraft & $X,Y,Z$ & 18 & 44.4 & 71.1 & 3.2 & 96.8 & Mario 64 & -- & 11 & 5.6 & 13.0 & 43.6 & 54.5 \\
Hexen II & $X,Y$ & 24 & 38.9 & 67.7 & 17.8 & 75.4 & NFS MW & -- & 14 & 0.0 & 42.2 & 59.0 & 37.7 \\
Genshin & $X,Y$ & 48 & 38.9 & 60.8 & 11.6 & 84.1 & Sekiro & -- & 8 & 0.0 & 10.3 & 67.2 & 31.9 \\
\bottomrule
\end{tabular}
\end{table}

\clearpage
\section{GTA~V Multi-Source Data Collection and Post-Processing Details}
\label{app:gtav-data}

\subsection{Multi-Source Corpus Breakdown}

Table~\ref{tab:gtav-collection} summarizes the composition, scale, post-processing features, and training roles of our $\sim$80-hour GTA~V gameplay episode corpus spanning open-source gameplay corpora, in-house mission playthroughs, and in-house task-specific episodes.

\begin{table}[!htbp]
\centering
\caption{\textbf{Overview of multi-source GTA~V data collection, curation, and training roles.} Summarizes the three complementary data streams composing our $\sim$80-hour curated GTA~V gameplay episode corpus.}
\label{tab:gtav-collection}
\small
\setlength{\tabcolsep}{2.8pt}
\begin{tabularx}{\linewidth}{@{}>{\raggedright\arraybackslash}p{0.16\linewidth} >{\raggedright\arraybackslash}p{0.22\linewidth} >{\raggedright\arraybackslash}X >{\raggedright\arraybackslash}p{0.22\linewidth}@{}}
\toprule
Data source & Composition \& scale & Key collection / post-processing features & Primary training role \\
\midrule
Open-source data & D2E-Original \citep{d2e} \& Gaming500 \citep{gaming500} & Unified 30~Hz key--mouse alignment and idle filtering & Expanding large-scale low-level motor priors \\
Mission playthroughs & Main-story missions and segmented side missions & 30~Hz key--mouse logs; VLM + key-anchor segmentation; multi-round diverse runs & Continuous gameplay dynamics, natural recovery, and multi-stage behavior \\
Task-specific episodes & Pre-designed combat, navigation, interaction \& driving tasks & 30~Hz key--mouse logs; capability \& state balance; diverse \& contrastive instructions; automated scene setup & Grounding diverse instruction following and contrastive disambiguation \\
\midrule
\textbf{Total} & \textbf{Three-stream curated corpus ($\sim$80~hours)} & Unified 5~Hz / 6-step 30~Hz chunks; run-level split against leakage & Progressive visual imitation to instruction following \\
\bottomrule
\end{tabularx}
\end{table}

\subsection{Recording Protocol and Unified Post-Processing}

All in-house gameplay episodes are recorded in third-person view at 30~Hz (1080p resolution, game ambient audio preserved, background music and dialogue subtitles disabled) using native keyboard-and-mouse controls under default bindings.

All in-house recordings and open-source corpora (D2E-Original \citep{d2e} and Gaming500 \citep{gaming500}) pass through a unified post-processing pipeline:
\begin{enumerate}[leftmargin=1.55em,itemsep=2pt,topsep=3pt]
  \item \emph{Single-frame synchronization:} Video, audio, and input streams are aligned to a shared reference clock via frame indices or presentation timestamps (PTS), enforcing synchronization error within one frame (33.3~ms); sessions with unverified drift or dropped frames are excluded from action supervision.
  \item \emph{Held-key reconstruction and 5~Hz chunk packing:} Continuous per-frame held-key states are reconstructed from low-level press and release events, and trajectories are packed into 5~Hz (200~ms) decision chunks pairing six 30~Hz key slots with aggregated chunk-level mouse displacements.
  \item \emph{Gap and idle filtering:} Windows crossing recording gaps or dominated by excessive idle intervals are discarded.
\end{enumerate}

\textbf{Observability filtering, key-anchored segmentation, and leakage-free splitting.} Post-hoc auditing filters out visually unobservable segments whose actions depend on off-screen cues or the minimap, retaining only clips grounded in visible gameplay and functional UIs. For continuous mission playthroughs, key-hold intervals serve as temporal anchors alongside sampled keyframes for VLM-assisted episode segmentation with human verification. Finally, all train/validation/test splits are grouped strictly by complete runs or save files so sibling clips and checkpoint retries never cross splits.

\subsection{Mission Playthroughs and Task-Specific Instruction Episodes}

\textbf{Mission playthroughs.} In-house playthroughs combine continuous main-story missions (spanning alternative heist branches, multiple endings, and varied behavioral styles such as traffic-compliant driving and spontaneous combat) with segmented side missions recorded at safe boundaries while excluding protracted low-density collection tasks. Non-playable menus, cutscenes, and loading screens are excluded from action supervision, while natural failures and checkpoint retries are preserved as separate attempts rather than spliced to fabricate single-pass successes.

\textbf{Task-specific instruction episodes and automated scene setup.} Task-specific episodes cover pre-designed tasks across ground locomotion, combat, object interaction, and driving. Sampling allocation balances foundational skills with challenging multi-opponent combat scenarios and varied starting equipment configurations. To strengthen visual-language grounding, tasks are executed across multiple map locations with randomized appearances, complemented by \emph{same-location contrastive instruction groups} that vary a single semantic factor (such as target object, direction, gait, weapon choice, or terminal state) from comparable initial views. When a location offers suitable geometry (e.g., cover, alleys, or elevation) but lacks required vehicles, props, or adversaries, an \emph{automated scene setup mechanism} populates the missing interactive objects and responsive NPCs according to task preconditions, preserving native map physics and data-collection efficiency.

\section{Detailed Construction and Evaluation Protocol of GameLoop-Bench}
\label{app:gtav-bench}

\subsection{Task Design Principles and Unified Schema}

\bench\ evaluates whether a visual-action policy can ground natural-language instructions in live GTA~V observations, select the right objects, control the character or vehicle, and reach the specified terminal state within a short-horizon budget. Each benchmark task is defined by a structured specification pairing its natural-language instruction, reproducible scene setup and opening configuration, and explicit success criteria (recording task identifier, category, site, player state, scene entities, and opening parameters), with the timing budget fixed across the suite.

To ensure fair visual grounding and unambiguous judging, all 100 tasks adhere to two core authoring principles:
\begin{enumerate}[leftmargin=1.55em,itemsep=2pt,topsep=3pt]
  \item \emph{Screen-grounded instructions:} Policy-facing instructions rely exclusively on visible objects, landmarks, state transitions, and action ordering (e.g., \textit{``Run along the sidewalk to the driveway entrance on the right''} or \textit{``Drive up to the intersection and brake to a stop''}), avoiding off-screen street names, unobservable metric distances, or arbitrary time counts. Numerical quantities are retained only when they define relational structure among visible objects (e.g., two traffic cones or two taxis).
  \item \emph{Channel isolation between policy and evaluator:} During evaluation, the policy receives solely the live RGB frame stream and the natural-language instruction. Evaluator-only metadata---including success criteria, reference gameplay episodes, internal entity identifiers, and telemetry---remain strictly confined to the evaluation harness and judging pipeline.
\end{enumerate}

\subsection{Field Calibration, Native-Facility Priority, and Entity Placement}

To maintain photorealistic open-world diversity without introducing synthetic arena artifacts, site selection and scene setup follow a \emph{native-facility-first} rule:
\begin{itemize}[leftmargin=1.4em,itemsep=2pt,topsep=3pt]
  \item \emph{Native fixtures (38 tasks):} Tasks requiring climbable ladders, interactive seating, or store clothing racks are placed directly at field-verified native world locations where collision, interaction prompts, and save-state unlocks are confirmed live.
  \item \emph{Minimal task-essential entities (62 tasks):} Where a task requires specific vehicles, props, or situational NPCs, only the minimal required entities are declared in local player-centric coordinates (right, forward, up) relative to the character's initial heading---totaling 78 spawned entities across the 100-task suite (45 vehicles, 20 props, and 13 situational NPCs). Situational NPCs (e.g., a sparring coach or a taxi driver) activate only upon policy handoff so the policy retains genuine perception and reaction windows.
\end{itemize}

Every site undergoes field calibration: placing the actor and waiting for collision/world streaming, tuning character yaw and camera pitch so actor, target, and traversal path are clearly framed without backlighting or occlusion, executing the full action end-to-end, and recording reproducible world coordinates and camera parameters in the frozen benchmark specification.

\subsection{Four-Stage Scene Setup and In-Game Verification}

A unified in-game scene-setup module interprets each task specification and reconstructs every episode through a deterministic four-stage lifecycle (Table~\ref{tab:gtav-plugin-lifecycle}).

\begin{table}[!htbp]
\centering
\caption{\textbf{Four-stage scene-setup lifecycle in \bench.} Each task transitions deterministically from scene preparation and opening verification through policy handoff and post-episode cleanup.}
\label{tab:gtav-plugin-lifecycle}
\small
\setlength{\tabcolsep}{3.0pt}
\begin{tabularx}{\linewidth}{@{}>{\raggedright\arraybackslash}p{0.16\linewidth} YY@{}}
\toprule
Stage & Scene-setup \& harness operations & Verification criteria \\
\midrule
\textbf{1.~Prepare} & Load and position player, set camera, spawn required vehicles/props/NPCs, and set time of day if specified. & Confirm landing coordinates, entity count, and identity; abort before timing starts if floor mismatch or missing target occurs. \\
\textbf{2.~Opening} & Position actor in vehicle seat or cover when required; verify facility prompts, traffic signals, or vehicle states. & Validate landing and handoff states, posture, interaction eligibility, and rendered camera pitch. \\
\textbf{3.~Start} & Re-verify opening readiness, log game clock, trigger situational NPC behaviors, and hand control to the policy. & Separate setup actions from policy inputs; record exact handoff timestamp and game clock. \\
\textbf{4.~Clear} & Release keyboard--mouse inputs upon early finish or budget expiry, hold post-release observation, despawn spawned entities, and restore control. & Save episode logs and video; exit native menus/seats and confirm clean state before next task. \\
\bottomrule
\end{tabularx}
\end{table}

All 100 tasks pass full in-game trajectory verification: each task is executed from its exact reconstructed opening through completion and verified against video, action logs, and telemetry. Every frozen entry archives start/end snapshots, action logs, and a full reference episode video (90 tasks using standard gameplay cameras and 10 tasks supplemented with dedicated side/wide verification views for fine actions obscured from behind, such as reloading or tight parking; verification cameras serve reference documentation only and are never exposed to evaluated policies). The frozen task catalog and scene-setup module are co-versioned to ensure reproducible configuration parity across evaluation runs.

\subsection{Execution Regimes, VLM Judging, and Transparent Metrics}

\textbf{Timing and recording.} Timing begins at policy handoff on the in-game clock under live unpaused Real-Time execution. Each task grants a 20~s action budget (early termination permitted), followed by a 1.3~s post-release game-time observation tail to confirm full stops, stance stabilization, or triggered UI transitions. Evaluation recordings capture the visible 16:9 viewport ($800\times 450$ at 10~fps with actual sample timestamps), with non-playable infrastructure overhead (scene setup, encoding, and judging) excluded from actionable game time.

\textbf{VLM judging and metrics.} Episode outcomes are scored by a fixed VLM video judge (Qwen3.5-9B) given uniformly sampled frames (including endpoints), timestamps, the task instruction, and the explicit success criteria, with disputed or ambiguous cases verified manually against the full video. We report the overall task completion rate across all 100 tasks. Infrastructure or setup aborts are logged separately from policy failures so environment issues are never conflated with policy capability.

\end{document}